\documentclass[10pt,twocolumn,letterpaper]{article}

\usepackage{comment}

\newenvironment{paperlist}
  {\begin{enumerate}[label=(\roman*)]}
  {\end{enumerate}}
\usepackage[pagenumbers]{cvpr} 

\usepackage[bottom]{footmisc}

\definecolor{cvprblue}{rgb}{0.21,0.49,0.74}
\usepackage[pagebackref,breaklinks,colorlinks,allcolors=cvprblue]{hyperref}

\def\confName{CVPR}
\def\confYear{2027}

\title{Don't Disconnect, Just Redirect: Rotation-Based Residual Steering for Multi-Instance Image Editing}

\author{
Jing-Cheng Yang$^{1}$ \quad
Ling Lo$^{2}$ \quad
Jian-Yu Jiang-Lin$^{1}$ \quad
Wen-Huang Cheng$^{1}$\\
$^{1}$National Taiwan University \quad
$^{2}$National Tsing Hua University
}

\begin{document}
\twocolumn[{%
\renewcommand\twocolumn[1][]{#1}%
\maketitle
\begin{center}
  \centering
  \captionsetup{type=figure}
  \includegraphics[width=\textwidth]{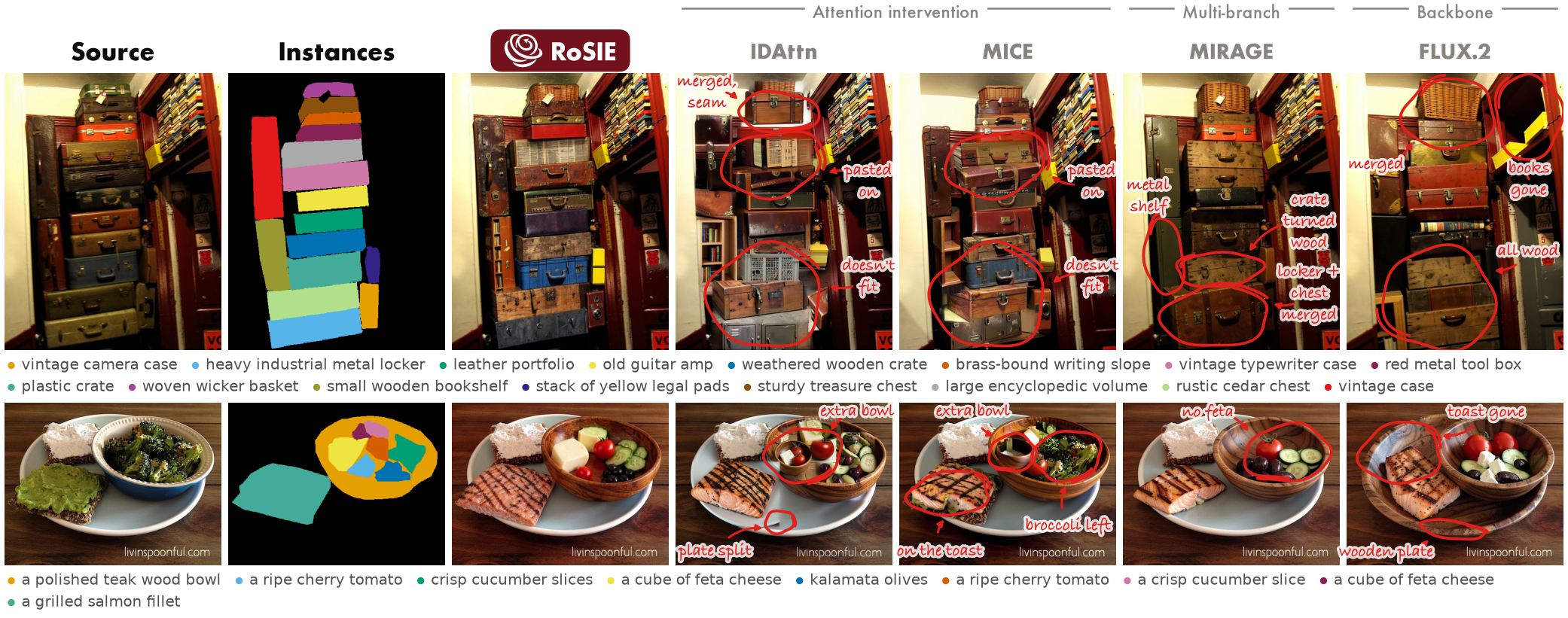}
  \captionof{figure}{\textbf{Multi-instance editing.} Each instance (coloured masks; targets listed below each row) is edited to its own target. RoSIE edits every instance accurately while keeping the scene coherent. The baselines either lose quality, with seams, merged objects and pasted-on regions, or blend in well but edit the wrong objects or miss targets. Red annotations mark the failures.}
  \label{fig:teaser}
\end{center}%
}]

\begin{abstract}

Multi-instance image editing requires a model to execute several local instructions simultaneously while preventing interference between edits and maintaining visual coherence. Existing methods commonly separate edits through independent denoising branches or attention restrictions, but often produce visually incoherent results with visible seams or artifacts. To address this tension, we propose \textbf{RoSIE} (\textbf{Ro}tation-based \textbf{S}teering for \textbf{I}nstance \textbf{E}diting), a training-free framework that steers residual updates after each transformer block, preserving cross-instance interactions during attention computation. RoSIE derives complementary steering signals from reference-image, instruction, and neighboring-instance tokens within the same forward pass to control source appearance, guide target semantics, and discourage instance fusion. It combines these objectives into a single rotation of each token’s residual-update deviation, adjusting its direction while preserving its magnitude. Experiments on multi-instance editing benchmarks demonstrate improved instance disentanglement and edit fidelity with limited perceptual quality degradation, yielding a more favorable trade-off than existing approaches. Further analyses show that rotation-based steering offers a better edit-fidelity–quality trade-off than additive steering under matched average strength. The same steering configuration also transfers from FLUX.2 Klein 4B to the deeper 9B model without retuning.
\end{abstract}

\section{Introduction}
Modern diffusion and flow-matching models have demonstrated remarkable capabilities in instruction-based image editing, enabling high-fidelity modifications of source images through text instructions~\cite{flux1kontext,flux2,qwenimage,step1xedit,seededit3,gemini3pro}. However, these models typically rely on global instruction conditioning, requiring the model to infer both what to edit and where to apply the edit from natural-language instructions alone. Without explicit spatial grounding, the model may struggle to associate each instruction with its intended instance, resulting in edits being applied to the wrong objects or inadvertently affecting neighboring instances.

Multi-instance editing approaches address this ambiguity by associating instructions with a spatially defined instance mask. The goal is to apply distinct edits to their intended instances, while preventing interference between edits and maintaining overall scene coherence. Existing approaches generally follow two paradigms. Multi-branch approaches edit instances independently to reduce interference and subsequently merge their results~\cite{multidiffusion,lomoe,chen2025regionaware,oir,splitflow,paralleledits,layeredit, mirage}. However, their computational overhead increases with the number of instances, motivating attention-control methods that edit multiple instances within a shared generation process~\cite{breakingpoint,dreamrenderer,mice,bindedit}. These methods typically employ attention masks to restrict interactions across instance regions, reducing the inference time while preventing interference between instances.

Nevertheless, attention isolation can compromise visual coherence.  As illustrated in Fig.~\ref{fig:teaser}, restricting cross-instance attention can produce visually disconnected, copy-and-paste-like results, whereas unrestricted image-to-image interactions can cause neighboring edits to fuse. A similar tension arises in multi-branch methods such as MIRAGE~\cite{mirage}, where later joint denoising helps maintain coherence but can reintroduce interference between edits. 
The contrasting failure modes highlight a key challenge in multi-instance editing: disentangling instance-specific edits without disrupting the visual interactions needed for coherent image composition.

To address such challenge, we propose \textbf{RoSIE} (\textbf{Ro}tation-based \textbf{S}teering for \textbf{I}nstance \textbf{E}diting), a training-free framework for multi-instance image editing that disentangles instance-specific edits while preserving cross-instance visual interactions. Rather than restricting information exchange during attention computation, RoSIE intervenes in the residual updates produced by each transformer block, after visual information has been integrated across regions. To guide these updates, RoSIE leverages complementary steering signals from reference-image, instruction, and latent tokens within the same forward pass. Specifically, reference-image tokens provide anchors for suppressing source appearance within edited regions and preserving the surrounding scene, while instruction tokens guide each instance toward its desired target semantics. Meanwhile, latent tokens from neighboring instances provide separation anchors to discourage unintended fusion, particularly near instance boundaries.

To integrate these complementary objectives, we introduce rotation-based steering that adjusts the direction of each token's residual-update deviation while preserving its magnitude. Unlike additive steering, whose angular effect depends on the magnitude of the original update, our formulation enables magnitude-preserving directional control and combines multiple steering objectives into a single rotation. Extensive experiments on multi-instance image editing benchmarks demonstrate that RoSIE achieves stronger edited instance disentanglement while better preserving perceptual quality compared with existing approaches. Our further analyses show a more favorable edit-fidelity–quality trade-off than additive steering under matched average strength, along with flexible instance-level control over editing intensity. Moreover, the same steering configuration transfers from FLUX.2 Klein 4B to the deeper 9B model without retuning, demonstrating its applicability across model scales. Our main contributions are summarized as follows:

\begin{itemize}
    \item We introduce a training-free framework for multi-instance image editing that disentangles instance-specific edits through post-block residual intervention, preserving cross-instance visual interactions without relying on visual attention isolation.
    \item We develop a rotation-based residual steering mechanism that leverages complementary signals from reference-image, instruction, and neighboring-instance tokens to jointly control editing objectives through magnitude-preserving directional adjustments.
    \item Extensive experiments demonstrate improved instance disentanglement with favorable perceptual quality, flexible instance-level editing control, and transferability across model scales without parameter retuning.
\end{itemize}

\section{Related Work}
\label{sec:related}

\subsection{Multi-instance Image Editing}
Multi-instance image editing applies distinct instructions to spatially specified objects while maintaining scene coherence~\cite{imgedit,mirage,mun2025leakage}. Sequential approaches apply instructions across multiple editing rounds, requiring repeated generation and risking error accumulation~\cite{paralleledits,zhou2025multiturn}. Multi-branch approaches instead decompose editing into separate computations, including regional or semantic branches~\cite{multidiffusion,lomoe,chen2025regionaware,splitflow,mirage}, object-specific inversion and reassembly~\cite{oir}, and layer decomposition and fusion~\cite{layeredit}. While reducing interference between editing conditions, these approaches can incur additional computational overhead and introduce inconsistencies when combining edited regions. On the other hand, joint editing methods process multiple instructions within a shared generation process, using attention guidance~\cite{mdeedit,bindedit} or regional attention control~\cite{breakingpoint,mice} to associate edits with their intended instances. However, restricting cross-instance image attention can limit the contextual interactions needed for coherent composition. RePlan~\cite{replan} preserves these interactions through regional text binding and unrestricted image-to-image attention, but does not explicitly prevent editing interference, potentially leading to unintended appearance fusion. In contrast, our method reduces cross-instance interference while preserving visual interactions for image coherence.

\subsection{Activation Steering in Generative Models}
Activation steering controls generative models by intervening in their internal representations. Early studies explore semantic manipulation in U-Net feature spaces~\cite{asyrp,haas2024hspace,jeong2024hspace}, while subsequent methods derive steering directions from contrastive activations~\cite{casteer,medsteer,shift,semanticsteering}, attention outputs~\cite{fluxspace}, or sparse-autoencoder features~\cite{surkov2024sae,tinaz2025sae,shabalin2025sae}. Beyond the choice of steering signals, previous methods differ in how they modify representations. Additive interventions can alter activation magnitudes~\cite{fluxspace,shabalin2025sae}, while other approaches employ explicit renormalization~\cite{equisteer}. In language models, rotation-based steering~\cite{selectivesteering,sphericalsteering} and geodesic updates~\cite{geosteer} have also been explored for directional control. However, multi-instance image editing introduces an additional requirement: different objects must follow distinct steering objectives while sharing visual context. Our method therefore combines reference-image, instruction, and neighboring-instance signals into a single rotation of each token's residual-update deviation, preserving its magnitude without additional model evaluations.

\providecommand{\ours}{RoSIE}  
\providecommand{\n}{\mathrm{n}}

\section{Method}
\label{sec:method}

\subsection{Overview}
\label{sec:overview}

\begin{figure*}[t]
  \centering
  \includegraphics[width=\textwidth]{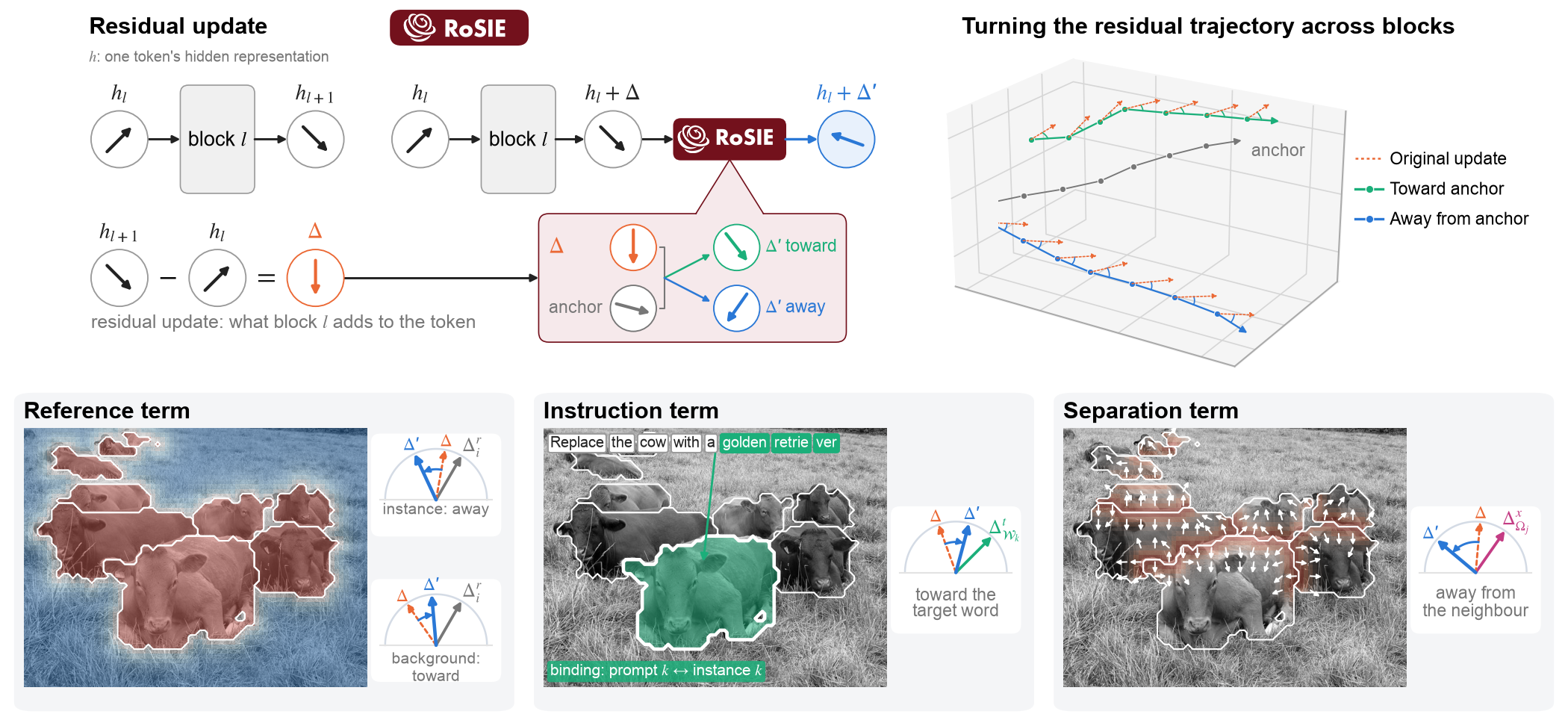}
  \caption{\textbf{Overview.} After every block, \ours{} turns the token-specific part of each latent token's
  update on its sphere: inside instances away from what its reference token writes, toward its instruction and
  away from touching neighbours; in the background toward what its reference token writes. The length of every
  update is kept.}
  \label{fig:overview}
\end{figure*}



Given a source image $I$ and $K$ instances with binary masks $M_k \in \{0,1\}^{H\times W}$ and editing instructions $p_k$, we aim to follow all instructions while maintaining scene coherence. In MMDiTs, noisy image tokens $x$, source-image reference tokens $r$, and instruction tokens $t$ are processed jointly. We adopt regional text binding~\cite{mice,regionalprompting} to associate each instruction with its intended region. However, restricting image-to-image attention can compromise visual coherence, while unrestricted interactions can cause interference between instances.

We introduce \textbf{\ours{}}, which steers latent residual updates after each transformer block, allowing visual information to be integrated before instance-specific control. Steering directions derived from reference, instruction, and latent tokens within the same forward pass guide source-to-target replacement, discourage instance fusion, and preserve unedited regions, without restricting image-to-image attention or requiring multi-branch computation.

\subsection{Anchor-Guided Residual Steering}
\label{sec:rotation}
\paragraph{Post-block Residual Intervention.} \ours{} intervenes in the residual updates produced by each transformer block. Let $h_i^{x,\mathrm{in}}$ denote the input hidden state of the $i$-th latent image token, and $\Delta_i^x$ its residual update computed by the block.
The standard update is $h_i^{x,\mathrm{out}} = h_i^{x,\mathrm{in}} + \Delta_i^x$. \ours{} replaces $\Delta_i^x$ with a steered update
$\widetilde{\Delta}_i^x$, yielding
\begin{equation}
    h_i^{x,\mathrm{out}}
    = h_i^{x,\mathrm{in}}
    + \widetilde{\Delta}_i^x,
\end{equation}
while leaving the reference and text token updates without direct steering. The post-block intervention allows contextual interactions to occur before instance-specific control is applied.

\paragraph{Rotation-based Steering.}
Applying steering across transformer blocks requires a consistent interpretation of steering strength despite variations in update magnitudes. Inspired by token-level activation steering~\cite{shift,fluxspace,casteer}, a straightforward approach is to add scaled steering vectors to latent updates. However, even with normalized steering vectors, a fixed coefficient produces different angular changes depending on the magnitude of each update. In our empirical analysis, latent-update magnitudes vary substantially across blocks, yielding inconsistent angular effects under a fixed additive coefficient (see \cref{supp:additive} in the supplement).

We therefore formulate steering as a rotation, providing a magnitude-independent interpretation of steering strength. We apply rotation to centered residual updates without directly modifying the mean update across spatial tokens. Specifically, we decompose each standard latent update as
\begin{equation}
\label{eq:centre}
    \Delta_i^x = \bar{\Delta}^x + \delta_i^x,
    \qquad
    \bar{\Delta}^x =
    \frac{1}{N}\sum_{j=1}^{N}\Delta_j^x,
\end{equation}
where $N$ is the number of latent image tokens. We rotate token-wise deviation $\delta_i^x$ while preserving the norm, then add back the original $\bar{\Delta}^x$. 

\paragraph{Anchor-guided Rotation.}
\ours{} guides each rotation using anchor vectors $a$ derived from reference, instruction, or latent-token updates. Given the normalized anchor $\hat a = a/\|a\|$ and the normalized token-wise deviation $u_i = \delta_i^x/\|\delta_i^x\|$, we define the rotation direction by projecting $\hat a$ onto the subspace orthogonal to $u_i$:
\begin{equation}
    e_i =
    \frac{\hat a - (\hat a^\top u_i)u_i}
    {\|\hat a - (\hat a^\top u_i)u_i\|}.
\end{equation}
Using $u_i$ and $e_i$ as an orthonormal basis, we define the anchor-guided rotation operator:
\begin{equation}
\label{eq:rotation}
    \widetilde{\Delta}_i^x
    = \Phi(\Delta_i^x; a, \kappa)
    = \bar{\Delta}^x
    + \|\delta_i^x\|
    \left(
        \cos\theta_i\,u_i
        + \sin\theta_i\,e_i
    \right),
\end{equation}
where $\theta_i$ is the signed rotation angle. The operation preserves the magnitude of the token-wise deviation while adjusting its direction
within the plane spanned by the deviation and anchor.

The rotation angle $\theta_i$ is determined by the steering strength $\kappa \in [-1,1]$ and the angular distance $\psi_i = \arccos(u_i^\top\hat a)$:
\begin{equation}
\label{eq:rotation_angle}
    \theta_i =
    \begin{cases}
        \kappa\psi_i,
        & \kappa \geq 0,\\
        \kappa[\frac{\pi}{2}-\psi_i]_+,
        & \kappa < 0,
    \end{cases}
\end{equation}
where $[z]_+ = \max(z,0)$. Positive $\kappa$ rotates toward the anchor (full alignment at $\kappa=1$), while negative $\kappa$ rotates positively aligned deviations toward orthogonality (reached at $\kappa=-1$), leaving others unchanged.

\subsection{Instance-Specific Editing Control}

We instantiate the anchor-guided rotation operator
with 3 complementary anchor objectives: source-to-target
guidance, boundary-aware instance separation, and
background preservation. Given $K$ instance masks
$\{M_k\}_{k=1}^{K}$, we downsample each mask to the
latent grid to obtain its token region $\Omega_k$.
We denote the union of instance regions by
$\Omega=\bigcup_{k=1}^{K}\Omega_k$ and the remaining
background region by $\mathcal{B}$.

\paragraph{Source-to-Target Guidance.}
Replacing an instance requires both suppressing its original appearance and introducing the desired target semantics. Here we achieve the complementary objectives using reference and instruction anchors.
For each latent token of instance $k$, $i\in\Omega_k$, we use the token-wise deviation of its spatially corresponding reference token as the source anchor, $a_i^{\mathrm{r}}=\delta_i^r$. We then steer the latent residual update away from this anchor to discourage persistence of the source appearance:
\begin{equation}
    \Phi(\Delta_i^x;
    a_i^{\mathrm{r}},-\kappa_r),
    \qquad i\in\Omega_k.
\end{equation}

Steering away from the source alone does not specify the desired replacement. To provide target-directed guidance, we derive an instruction anchor from the target words in each instance's prompt. Sharing the same feature dimension as image-token updates within transformer blocks~\cite{flux2}, text-token updates serve as candidate steering directions. Let $\mathcal{T}_k$ denote the set of target-word tokens for instance $k$ (e.g., \emph{red mug} in ``replace the cup with a red mug''). We define the target anchor as
\begin{equation}
    a_k^{\mathrm{t}}
    = \frac{1}{|\mathcal{T}_k|}
      \sum_{q\in\mathcal{T}_k}\Delta_q^t,
\end{equation}
and steer latent tokens in $\Omega_k$ toward it:
\begin{equation}
    \Phi(\Delta_i^x;
    a_k^{\mathrm{t}},\kappa_t),
    \qquad i\in\Omega_k.
\end{equation}


Unlike the reference and latent anchors, the instruction anchor uses the raw
text residual update rather than its deviation from the mean; centring it
yields similar scores but lower quality (\cref{supp:centring}).

To associate each instruction with its intended instance, we adopt regional text binding ~\cite{mice,regionalprompting}, restricting cross-modal attention between each instruction segment and its corresponding image region. It helps the target-word updates reflect instance-specific conditioning rather than information from unrelated instances. 

\paragraph{Boundary-Aware Separation.}
Nearby instances can unintentionally merge during multi-instance editing, as cross-instance interactions may cause interference, particularly near their boundaries. To mitigate this issue without restricting image-to-image attention, we steer latent residual updates near instance boundaries away from the updates of neighboring instances.

For instance $k$ and a neighboring instance $j$, we define the separation anchor as the mean token-wise deviation over region $\Omega_j$:
\begin{equation}
\label{eq:sep_anchor}
    a_j^{\mathrm{sep}}
    = \frac{1}{|\Omega_j|}
      \sum_{q\in\Omega_j}\delta_q^x.
\end{equation}
For each token $i\in\Omega_k$, we apply negative steering relative to this anchor:
\begin{equation}
\label{eq:separation}
    \Phi(\Delta_i^x;
    a_j^{\mathrm{sep}},
    -\kappa_g\gamma_{kj}(i)),
    \qquad j\neq k,
\end{equation}
where the distance-dependent weight is
\begin{equation}
    \gamma_{kj}(i)
    = \exp\left(
    -\frac{[\mathrm{dist}(i,\Omega_j)-1]_+}{\tau}
    \right).
\end{equation}
Here, $\mathrm{dist}(i,\Omega_j)$ denotes the distance from token $i$ to region $\Omega_j$, and $\tau$ controls the spatial decay. It concentrates separation steering near neighboring instances, allowing tokens farther away to retain their update directions.

\paragraph{Background Preservation.}
While editing the specified instances, \ours{} should preserve the surrounding scene. We adopt the same spatially corresponding reference anchor $a_i^{\mathrm{r}}=\delta_i^r$, but reverse the steering direction to encourage background updates to remain aligned with the source.
For each background token $i\in\mathcal{B}$, we apply
\begin{equation}
\label{eq:background}
    \Phi(\Delta_i^x;
    a_i^{\mathrm{r}},
    \kappa_b\omega(i)),
\end{equation}
where
\begin{equation}
    \omega(i)
    = 1-\exp\left(
    -\frac{[\mathrm{dist}(i,\Omega)-\mu]_+}
    {\tau_b}
    \right).
\end{equation}

The buffer $\mu$ relaxes preservation near edited regions to accommodate shape and contextual changes, such as shadows and reflections. Beyond it, preservation strengthens smoothly with distance, while $\kappa_b<1$ keeps alignment with the reference anchor partial.

\subsection{Steering Composition and Scheduling}
\label{sec:composition}

\paragraph{Steering Composition.}
A latent token may receive multiple steering
objectives within the same transformer block.
Since sequential rotations are order-dependent,
we combine their directions into a
single rotation.

Let $\mathcal{A}_i$ denote the set of anchor-strength
pairs acting on token $i$. Using the rotation angle
$\theta_i(a,\kappa)$ and tangent direction $e_i(a)$
defined in \cref{sec:rotation}, we aggregate their signed
angular displacements:
\begin{equation}
\label{eq:compose}
    v_i =
    \sum_{(a,\kappa)\in\mathcal{A}_i}
    \theta_i(a,\kappa)\,e_i(a).
\end{equation}
The final steered residual update is
\begin{equation}
\label{eq:composed_rotation}
    \widetilde{\Delta}_i^x
    = \bar{\Delta}^x
    + \|\delta_i^x\|
    \left(
        \cos\alpha_i\,u_i
        + \sin\alpha_i\,
        \frac{v_i}{\|v_i\|}
    \right),
\end{equation}
where $\alpha_i=\min(\|v_i\|,\theta_{\max})$
caps the total rotation angle at $\theta_{\max}$.
When $v_i=0$, the update remains unchanged.
This composition avoids order dependence while
preserving the norm of the token-wise deviation. The steering schedule and strengths are given in
Supp.~\ref{supp:schedule}.

\section{Experiments}
\label{sec:experiments}

\subsection{Setup}
\label{sec:setup}

\paragraph{Benchmarks.}
We evaluate \ours{} on two benchmarks of varying scene complexity. Our primary benchmark, \textit{MICE-Bench}~\cite{mice}, features crowded real-world scenes with complex backgrounds. \textit{LoMOE-Bench}~\cite{lomoe} provides less cluttered scenes, typically with 2--4 instances per image.




\paragraph{Evaluation Metrics.}
We evaluate three aspects of editing performance.
Details are provided in the Supp.~\ref{supp:metrics}.

\begin{paperlist}
  \item \textbf{Edit accuracy.}
  Following prior work~\cite{mice,lomoe},
  Localized CLIP (Loc~C) and Target CLIP (Tgt~C)
  measure target-text alignment for edited instance crops
  and full images, respectively.
  Attempt Rate (AR) measures the fraction of target
  instances substantially changed from the source.
  Background MAE ($\mathrm{MAE}_B$) measures background
  consistency after zeroing out instance bounding boxes.

  \item \textbf{Instance count (IC).}
  We use SAM2~\cite{sam2} to assess whether edited
  instances remain distinct, treating missing or
  merged objects as failures.

  \item \textbf{Perceptual quality.}
  We assess scene coherence using
  HarmonyIQA~\cite{harmonyiqa} and perceptual quality
  using the PQ component of VIEScore~\cite{viescore}.
\end{paperlist}

\paragraph{Baselines.}
We compare methods with different degrees of instance
isolation and include a binding baseline.

\begin{paperlist}
  \item \textbf{Full isolation.}
  MICE~\cite{mice} and IDAttn~\cite{breakingpoint}
  restrict cross-instance attention.
  LayerEdit~\cite{layeredit} and LoMOE~\cite{lomoe}
  process instances separately.

  \item \textbf{No or partial isolation.}
  End-to-End (Flux.2 klein 4B) jointly edits all
  instances without attention restrictions.
  MIRAGE~\cite{mirage} isolates instances during
  early denoising before switching to joint generation.

  \item \textbf{Binding baseline.}
  This baseline retains text-attribute binding
  while disabling all residual steering terms,
  isolating the contribution of our steering mechanism.
\end{paperlist}

\begin{table*}[t]
\centering
\footnotesize
\setlength{\tabcolsep}{3pt}
\begin{tabular}{@{}l ccccccc c ccccccc@{}}
\toprule
 & \multicolumn{7}{c}{MICE-Bench} & & \multicolumn{7}{c}{LoMOE-Bench} \\
\cmidrule(lr){2-8} \cmidrule(lr){10-16}
Method & Loc C$\uparrow$ & Tgt C$\uparrow$ & MAE$_B\!\downarrow$ & AR$\uparrow$ & IC$\uparrow$ & HIQA$\uparrow$ & PQ$\uparrow$
 & & Loc C$\uparrow$ & Tgt C$\uparrow$ & MAE$_B\!\downarrow$ & AR$\uparrow$ & IC$\uparrow$ & HIQA$\uparrow$ & PQ$\uparrow$ \\
\midrule
End-to-end$^\dagger$         & 25.75 & \textbf{25.37} & 7.89 & 89.4 & 85.59 & 43.81 & 7.66 && 28.39 & 25.70 & 5.92 & 87.0 & 98.43 & 44.16 & 7.44 \\
Binding$^\dagger$            & 25.86 & 25.08 & 3.94 & 76.9 & \textbf{98.53} & 43.42 & 7.04 && 29.13 & 25.79 & 4.34 & 90.1 & \textbf{99.48} & 43.76 & 7.23 \\
IDAttn$^\dagger$~\cite{breakingpoint} & \underline{27.33} & 25.27 & 5.98 & \underline{97.0} & 92.56 & 43.12 & 4.93 && \underline{30.05} & 26.14 & 5.65 & \underline{97.9} & 97.91 & 43.37 & 6.50 \\
LayerEdit~\cite{layeredit}   & 24.52 & 24.02 & 6.12 & 95.2 & 83.86 & 40.83 & 3.28 && 29.00 & 25.49 & 5.95 & 96.9 & 93.72 & 42.57 & 5.22 \\
LoMOE~\cite{lomoe}           & 25.22 & 24.93 & 6.11 & 94.7 & 92.29 & 42.07 & 4.62 && 29.36 & 26.04 & 5.46 & 95.3 & \underline{98.95} & 42.69 & 5.34 \\
MIRAGE$^\dagger$~\cite{mirage} & 25.79 & 24.93 & \textbf{2.14} & 87.4 & 89.36 & 43.68 & 7.38 && 29.40 & \underline{26.25} & \textbf{2.07} & 94.8 & 98.43 & 44.07 & 7.72 \\
MICE$^\dagger$~\cite{mice}   & 26.66 & 25.10 & 8.13 & 96.3 & \underline{97.64} & 43.03 & 5.82 && 29.25 & 25.58 & 5.84 & 94.3 & \textbf{99.48} & 43.51 & 7.03 \\
\textbf{Ours}                & \textbf{27.51} & \underline{25.30} & \underline{3.63} & \textbf{98.3} & 97.54 & 43.45 & 6.79 && \textbf{30.40} & \textbf{26.57} & \underline{3.92} & \textbf{99.5} & \textbf{99.48} & 43.63 & 7.41 \\
\bottomrule
\end{tabular}
\caption{\textbf{Overall Performance.} $^\dagger$Methods use the same backbone and sampling steps as \ours{}; LayerEdit and LoMOE use their original backbones. Instance Count is evaluated over instances in images completed by all methods.The best and second in bold and underlined.}
\label{tab:main}
\end{table*}

\subsection{Quantitative Comparison}
\label{sec:comparison}

\begin{figure}[t]
  \centering
  \includegraphics[width=\linewidth]{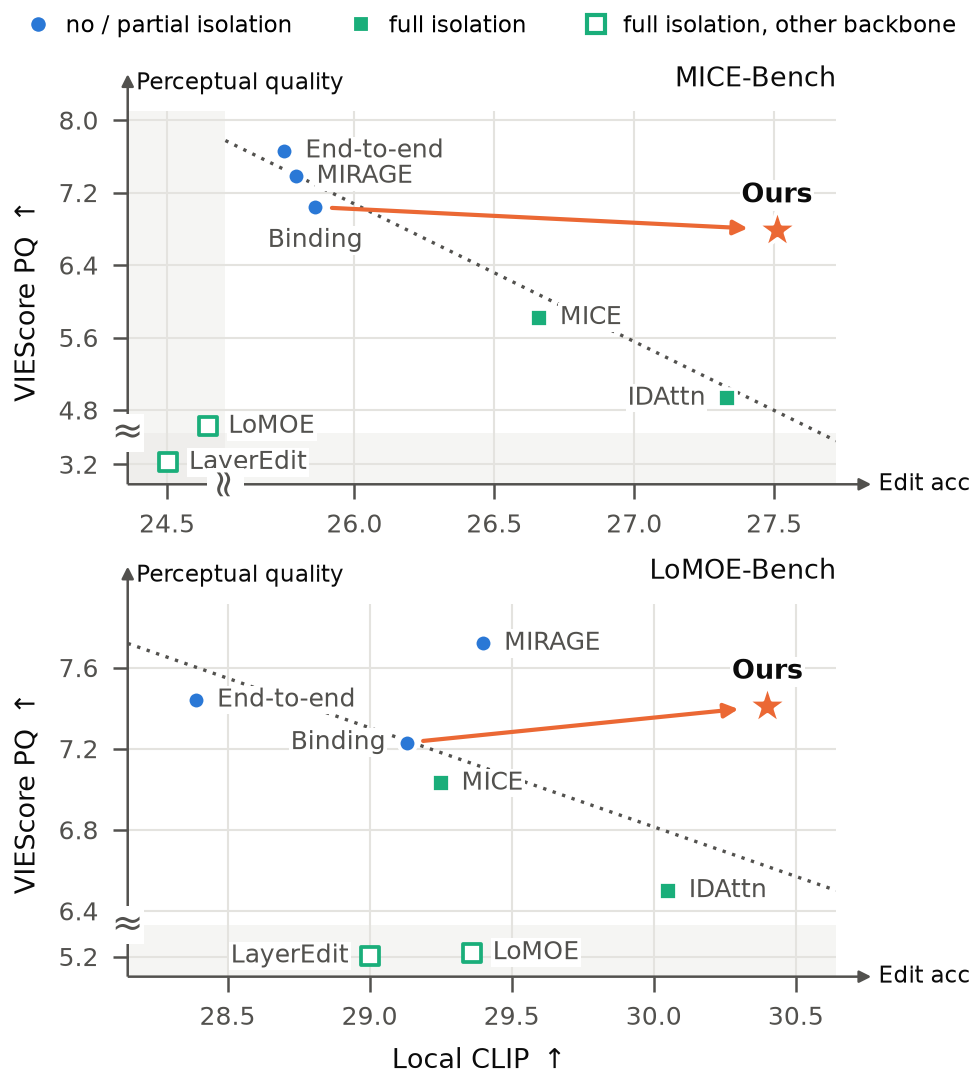}
  \caption{\textbf{Edit Accuracy vs.\ Perceptual Quality.} Higher and farther right is better. Dotted lines fit baselines sharing our backbone; flatter arrows from Binding to \ours{} indicate a more favorable trade-off.}
  \label{fig:tradeoff}
\end{figure}

\paragraph{Overall Performance.}

As shown in Tab.~\ref{tab:main}, \ours{} achieves the highest Localized CLIP (Loc~C) scores and attempt rates (AR) on both benchmarks, indicating more consistent editing of targeted instances and closer alignment with their instructions. It also maintains high IC score ($97.54\%$ and $99.48\%$), comparable to MICE and Binding, and achieves the second-lowest background error on both benchmarks, behind MIRAGE, which explicitly preserves the background. For global prompt adherence, \ours{} achieves the highest Target CLIP (Tgt~C) on LoMOE-Bench and the second-highest on MICE-Bench. These results demonstrate improved instruction adherence while largely preserving the background and keeping neighboring instances distinct.

\paragraph{Accuracy--Quality Trade-off.}
Figure~\ref{fig:tradeoff} compares editing accuracy and perceptual quality. Approaches that isolate cross-instance attention, such as MICE and IDAttn, achieve high editing accuracy but suffer from lower perceptual quality. Conversely, End-to-End and Binding preserve unrestricted visual interactions and achieve higher perceptual quality, but with weaker editing accuracy. MIRAGE partially bridges this gap through later joint denoising, although its editing accuracy remains lower on MICE-Bench. The dotted line represents the least-squares fit to the baseline results, providing a reference for their accuracy--quality trade-off. Notably, \ours{} lies above and to the right of this trend on both benchmarks, achieving stronger editing accuracy while retaining higher perceptual quality than the baseline trend would suggest.

The advantange is particularly evident when comparing Binding, MICE, and \ours{}, which share the same text-binding mechanism but differ in how they control editing interference. On MICE-Bench, introducing attention isolation in MICE improves Loc~C over Binding by $0.80$ at the cost of a $1.22$ reduction in PQ. In contrast, our residual steering improves Loc~C by $1.65$ and AR by $21.4$ percentage points, with only a $0.25$ reduction in PQ ($p=0.04$). On LoMOE-Bench, \ours{} improves Loc~C from $29.13$ to $30.40$ and AR from $90.1\%$ to $99.5\%$, without a significant change in PQ ($7.41$ vs.\ $7.23$, $p=0.89$). These findings suggest that the perceptual cost of attention isolation is not an inevitable consequence of stronger instance-specific editing: interference can instead be controlled after cross-instance visual information has been integrated.

\begin{figure*}[t]
  \centering
  \includegraphics[width=\textwidth]{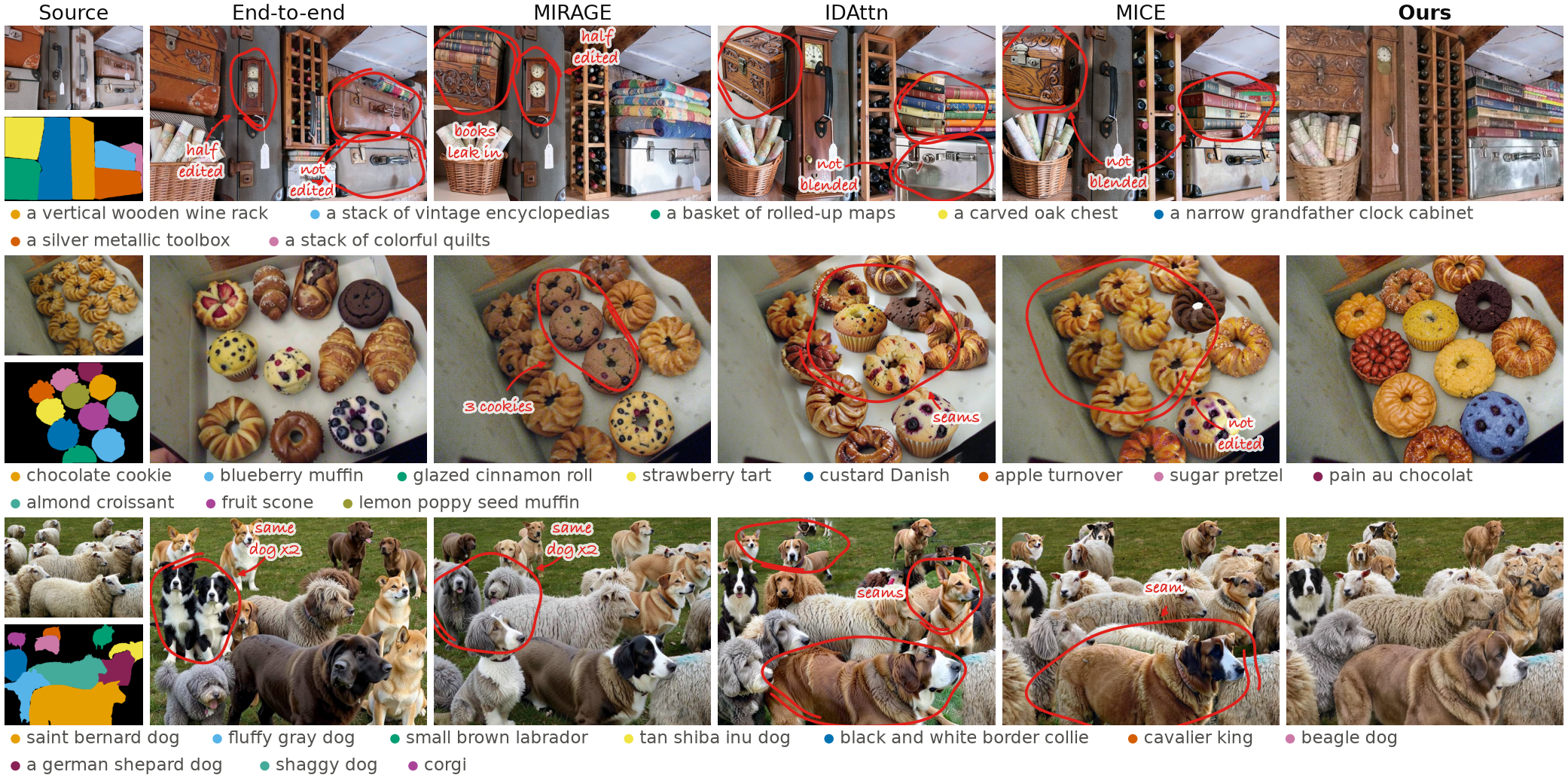}
  \caption{\textbf{Qualitative comparison across varying scene complexities on MICE-Bench.} From left to right: Source image, target color mask with instance legend, End-to-End pass (FLUX.2 Klein 4B), MIRAGE~\cite{mirage}, IDAttn~\cite{breakingpoint}, MICE~\cite{mice}, and \textbf{Ours}. Below each source mask, instance edit targets are color-coded to correspond with regions in the prompt masks.}
  \label{fig:qualitative}
\end{figure*}

\subsection{User Study}
\label{sec:userstudy}
We conduct a user study with 20 participants, each evaluating 25 image pairs comparing \ours{} with randomly selected baselines on edit completion and image naturalness, yielding 1,000 judgments. Among non-tied responses, participants prefer \ours{} for edit completion in $80.1\%$ of judgments and perceptual quality in $68.4\%$, supporting our quantitative results. VIEScore PQ achieves $71.5\%$ 2AFC agreement~\cite{zhang2018unreasonableeffectivenessdeepfeatures} with human quality judgments, comparable to the $69.4\%$ inter-rater agreement, supporting its use for perceptual evaluation. Study details and human validation of the instance count metric appear in Supp.~\ref{supp:userstudy}.




\subsection{Qualitative Results}
\label{sec:qualitative}


Figure~\ref{fig:qualitative} compares scenes with varied layouts and instance densities. In the shelving scene (top), End-to-End and MIRAGE preserve plausible composition but leave edits incomplete, while MICE and IDAttn introduce geometric inconsistencies: the chest appears from an awkward viewpoint, with a generated floor filling the remaining mask region. \ours{} completes the edits while preserving scene-consistent placement and perspective. In the pastry box scene (middle), End-to-End and MIRAGE alter the layout, retain source appearances, or transfer neighboring patterns. MICE leaves several pastries unchanged, while IDAttn introduces perspective distortions and artifacts. \ours{} applies distinct edits while preserving the arrangement.

The crowded animal scene (bottom row) further highlights the difficulty of separating nearby edits. End-to-End and MIRAGE modify unintended objects or assign target attributes to the wrong instances, whereas MICE and IDAttn introduce structural discontinuities, including truncated objects and visible seams. \ours{} applies the requested edits while better preserving instance boundaries and the surrounding scene. These examples illustrate the limitations of both unrestricted editing and visual attention isolation. Uncontrolled interactions can entangle instance-specific edits, while restricting them can disrupt visual composition. These examples show that \ours{} better separates instance-specific edits while preserving scene composition across varied layouts and instance densities.

\subsection{Instance-level Editing Control}
\label{sec:control}

Beyond improving editing performance, \ours{} provides direct control over which instances are edited and how strongly they are modified. Unlike CFG, which combines conditional and unconditional predictions, \ours{} uses information from a single forward pass, enabling localized control without changing prompts or masks or requiring additional model evaluations.

\begin{figure}[t]
  \centering
  \includegraphics[width=\linewidth]{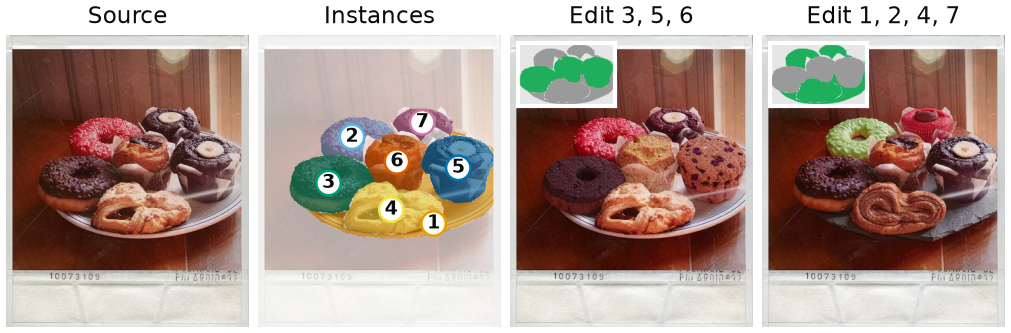}
  \caption{\textbf{Spatially Selective Editing.} Inset: edited (green) and kept (grey) instances. Same prompts and strengths throughout.}
  \label{fig:spatial}
\end{figure}

\paragraph{Spatially Selective Editing.}
Figure~\ref{fig:spatial} demonstrates that \ours{} can selectively edit or preserve different instances within the same scene. For instances to be preserved, positive reference steering ($\kappa_b>0$) encourages their original appearance. For selected instances, reference repulsion ($\kappa_r$) and instruction attraction ($\kappa_u$) are applied. By changing only which instances receive these steering terms, we obtain different editing while keeping the input fixed. For example, the plate becomes a slate only when selected.

\begin{figure}[t]
  \centering
  \includegraphics[width=\linewidth]{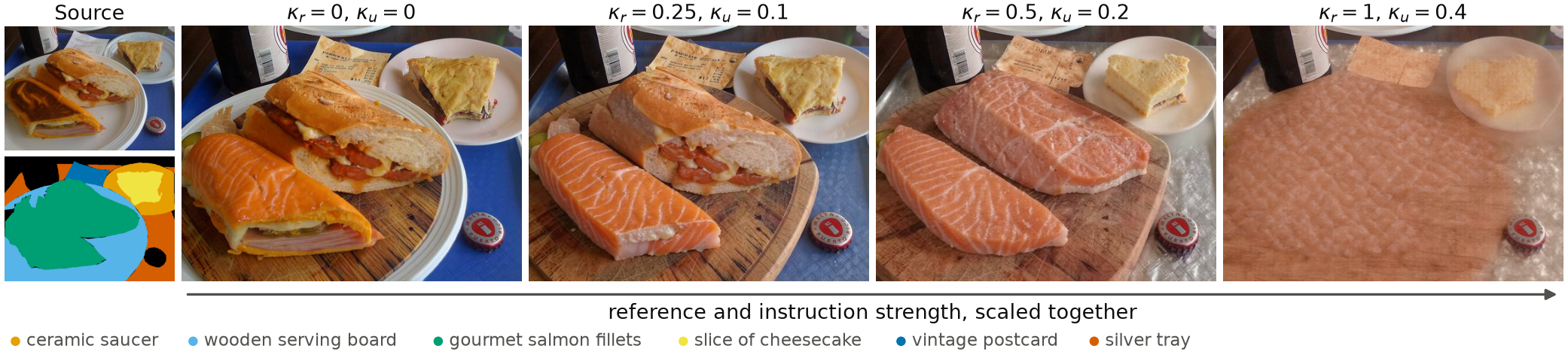}
  \caption{\textbf{Edit strength.} Reference strength $\kappa_r$ and instruction strength $\kappa_u$ raised
  together; separation and background at their defaults. Full $\kappa_r\times\kappa_u$ grid in the supplement.}
  \label{fig:scale}
\end{figure}

\paragraph{Continuous Edit-Strength Control.}
Figure~\ref{fig:scale} examines how editing behavior changes as the reference-repulsion strength $\kappa_r$ and instruction-attraction strength $\kappa_u$ increase together. At low strengths, several instances retain their source appearance or undergo incomplete transformations. Increasing the strengths promotes the requested edits, but excessive steering causes neighboring instances to blend together. Editing quality therefore does not improve monotonically with steering strength. The full $\kappa_r \times \kappa_u$ grid in the supplementary material further illustrates the complementary roles of the two terms \cref{supp:strength}. Balancing their strengths is therefore important for achieving well-formed edits.

\subsection{Ablation}
\label{sec:ablation}

\paragraph{Rotation vs.\ additive steering.}
We compare the rotation with additive steering on the instruction term alone, all other terms off. Following
SHIFT~\cite{shift}, the additive variant adds a fixed step $\alpha$ along the unit anchor $a^{\mathrm{t}}_k$ and
rescales the update to its original length, so the two differ only in whether the strength depends on the length of
the update. We calibrate $\alpha$ so that both turn the update by the same mean angle over all blocks and steps on 10
images, matching the rotation at $\kappa_u=0.15$ and $0.3$. Per block, however, the turning angle of the additive
step can vary from $2^\circ$ to $57^\circ$, while the rotation stays stable at $11$--$14^\circ$.

\begin{figure}[h]
  \centering
  \includegraphics[width=\linewidth]{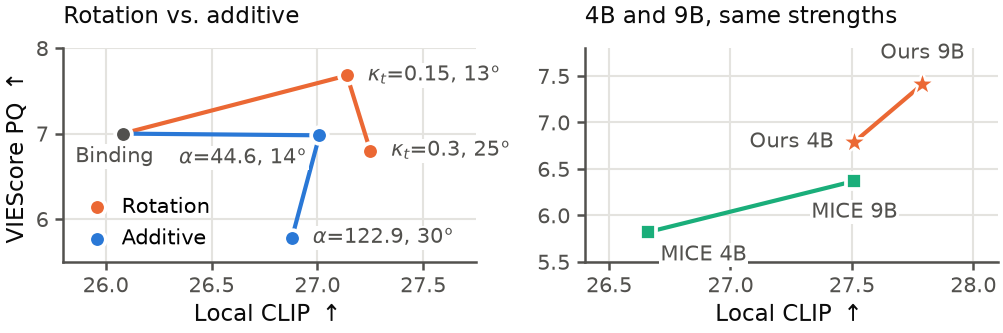}
  \caption{\textbf{Ablation.} Left: rotation vs.\ additive steering, target anchor only.
  Each line starts at Binding (no turn); the labels give the strength and the mean turn. Right: MICE and \ours{} on FLUX.2 klein 4B and 9B, each using its same settings across model scales.}
  \label{fig:ablation}
\end{figure}

Fig.~\ref{fig:ablation} shows the result on 50 MICE-Bench images. As the strength doubles, the PQ of the rotation
drops from $7.68$ to $6.80$ while its Local CLIP keeps rising ($27.14\to27.25$). The additive step drops from
$6.98$ to $5.78$, and the artifacts from the over-turned also lowers its Local CLIP ($27.01\to26.88$). The rotation is thus more stable across strengths.

\paragraph{Model size.}
To test whether the same strengths transfer to a deeper model, we run \ours{} on FLUX.2 klein 9B, which has 8
double-stream and 24 single-stream blocks instead of 5 and 20, with the strengths of the 4B model unchanged; only
the lists of blocks are extended to cover the new ones. We compare with MICE on the same backbone
(Fig.~\ref{fig:ablation}, right). Both methods improve with the larger model in Local CLIP and in perceptual quality. \ours{} stays ahead of MICE in
both on either backbone, with a lead in PQ of about one point, so the strengths set on one model carry over to a
deeper one without retuning.

\section{Limitations and future work}
Although \ours{} requires no block-specific fitting, our evaluation is limited to FLUX.2 Klein 4B and 9B; transfer to other architectures, such as Qwen-Image or SD3, remains unexplored. Excessive instruction attraction or reference repulsion can also produce foggy or grey appearances and disrupt image structure, motivating adaptive steering-strength selection.

\section{Conclusion}

We presented \ours{}, a training-free method for multi-instance image editing in MMDiTs. \ours{} preserves the full in-context computation of each transformer block, then rotates its residual update using anchors derived from reference-image, instruction, and neighbouring-instance tokens. This post-write intervention controls both where an edit is applied and what it changes, without restricting cross-instance context during generation. Across our evaluations, \ours{} achieves state-of-the-art disentanglement while retaining higher perceptual quality than prior baselines, yielding a more favourable disentanglement--quality trade-off. Its instance-specific turns also provide direct control over which instances are edited and over edit strength. The same steering settings transfer from FLUX.2 Klein 4B to the deeper 9B model without adjustment.

\section*{LLM Usage Statement}

In this work, large language models (LLMs) were used as research and writing
assistants. All LLM use took place in interactive sessions under direct author
supervision, including agentic coding and literature-search tools
(Claude Code, Anthropic) whose outputs were reviewed by the authors; no autonomous or automated research pipelines were used, and no LLM or AI tool
was used to create, synthesize, or annotate data, except for the
evaluation models described in Sec.~4.1. All
LLM-generated code and text were reviewed, edited, and verified by the
authors, who take full responsibility for all submitted content. LLMs were
used as follows:
\begin{enumerate}
    \item \textbf{Code and implementation} (Claude, Anthropic): generating and
          debugging experimental and evaluation code, implementing comparison
          baselines, and generating plotting code for figures and charts;
    \item \textbf{Related work} (Claude, Anthropic): searching and organizing
          the literature and drafting related-work text, with all citations
          checked by the authors;
    \item \textbf{Writing} (Claude, Anthropic; ChatGPT, OpenAI): drafting and
          outlining sections from author-provided content, and correcting grammar;
    \item \textbf{Experiments, figures, and research ideas} (Claude, Anthropic):
          refining author-produced experiment designs, analyses, figures, and
          claims through discussion and editing.
\end{enumerate}
{
    \small
    \bibliographystyle{ieeenat_fullname}
    \bibliography{main}
}

\clearpage
\setcounter{page}{1}
\maketitlesupplementary

\appendix

\newcommand{\suppitem}[2]{\noindent\hyperref[#1]{\makebox[1.6em][l]{\ref*{#1}.}#2}\dotfill\pageref*{#1}\par}
\newcommand{\suppsubitem}[2]{\noindent\hspace*{1.6em}\hyperref[#1]{\makebox[2.2em][l]{\ref*{#1}}#2}\dotfill\pageref*{#1}\par}

\section*{Contents}
\suppitem{supp:impl}{Implementation details}
\suppitem{supp:ci}{Confidence intervals}
\suppitem{supp:metrics}{Evaluation metrics}
\suppsubitem{supp:ar}{Attempt rate}
\suppsubitem{supp:objcons}{Instance count}
\suppsubitem{supp:vie}{VIEScore PQ}
\suppsubitem{supp:userstudy}{User Study}
\suppitem{supp:qualitative}{Qualitative results}
\suppsubitem{supp:failure}{Failure cases}
\suppitem{supp:longcat}{Second backbone: LongCat-Image-Edit}
\suppitem{supp:strength}{Full edit-strength grid}
\suppitem{supp:ablation}{Ablations}
\suppsubitem{supp:whole}{Effect of Residual Centering}
\suppsubitem{supp:centring}{Effect of Instruction Anchor Centering}
\suppsubitem{supp:separation}{Boundary-aware separation strength}
\medskip

\section{Implementation details}
\label{supp:impl}

\subsection{Steering schedule}
\label{supp:schedule}
We apply steering after each transformer block,
with strengths adjusted across denoising steps.
Specifically, reference and separation strengths
are scaled by the noise level $\sigma_s$ at
denoising step $s$, gradually reducing their
influence as sampling progresses. Instruction
guidance remains active without noise-level
scaling to maintain target-directed steering.
Separation steering is further restricted to
the first two denoising steps. The complete
schedule and hyperparameters are summarized
in \cref{tab:schedule}.

\begin{table}[b]
  \centering
  \small
  \setlength{\tabcolsep}{4pt}
  \begin{tabular}{llccc}
    \toprule
    Term & Anchor & Steps & Strength & $\times\sigma_s$ \\
    \midrule
    Reference ($\Omega$, away)          & $a^{\mathrm{r}}_i$     & all  & $\kappa_r=0.25$ & \checkmark \\
    Background ($\mathcal{B}$, toward)  & $a^{\mathrm{r}}_i$     & all  & $\kappa_b=0.35$ & \checkmark \\
    Instruction                         & $a^{\mathrm{t}}_k$     & all  & $\kappa_u=0.2$  & -- \\
    Separation                          & $a^{\mathrm{sep}}_j$   & 0, 1 & $\kappa_g=0.9$  & \checkmark \\
    \bottomrule
  \end{tabular}
  \caption{\textbf{Steering schedule.} FLUX.2-klein-4B, 4 denoising steps, all double- and single-stream blocks.
  Buffer $\mu=1$, $\tau_b=2$ (background); $\tau=2$ (separation); rotation cap $\theta_{\max}=90^\circ$.}
  \label{tab:schedule}
\end{table}

\subsection{Update magnitude and the additive baseline}
\label{supp:additive}
The latent-update length varies widely across blocks: on a 10-image calibration set, the mean over instance tokens
is about $36$ in the first double-stream blocks and about $1500$ in the last single-stream blocks, a roughly 40-fold
range. A fixed additive step therefore has no consistent strength across depth: it produces a large turn when the
update is short and a small turn when it is long. This is why we use rotation, whose strength directly controls an
angular turn and does not depend on the update length.

For the additive baseline in \cref{sec:ablation}, we follow SHIFT~\cite{shift}: we add a fixed step along the unit
instruction anchor and rescale to the original length,
$\boldsymbol{\delta}^{x}_i \leftarrow \lVert\boldsymbol{\delta}^{x}_i\rVert\,
\n\big(\boldsymbol{\delta}^{x}_i + \alpha\,\n(a^{\mathrm{t}}_k)\big)$. We use the calibration set only to choose
$\alpha$ to approximately match the rotation's mean turn at $\kappa_u=0.15$ and $0.3$
($\alpha=44.6$ and $122.9$). Even after this matching, the additive turn varies strongly by block: at the two
strengths, it ranges from about $2^\circ$ to $57^\circ$ and from about $5^\circ$ to $75^\circ$, respectively,
whereas rotation stays within $11$--$14^\circ$ and $20$--$27^\circ$. The matched-strength comparison in
\cref{sec:ablation} then tests whether this more uniform control yields better edits.


\begin{table*}[t]
\centering
\small
\setlength{\tabcolsep}{3pt}
\resizebox{\textwidth}{!}{%
\begin{tabular}{@{}l cccccc@{}}
\toprule
Method & Loc C$\uparrow$ & Tgt C$\uparrow$ & MAE$_B\!\downarrow$ & AR$\uparrow$ & HIQA$\uparrow$ & PQ$\uparrow$ \\
\midrule
\multicolumn{7}{@{}l}{\emph{MICE-Bench}} \\
End-to-end$^\dagger$ & 25.75 {\scriptsize[25.46, 26.04]} & 25.37 {\scriptsize[25.02, 25.72]} & 7.89 {\scriptsize[7.26, 8.53]} & 89.4 {\scriptsize[87.0, 91.6]} & 43.81 {\scriptsize[43.50, 44.11]} & 7.66 {\scriptsize[7.39, 7.92]} \\
Binding$^\dagger$ & 25.86 {\scriptsize[25.57, 26.15]} & 25.08 {\scriptsize[24.70, 25.44]} & 3.94 {\scriptsize[3.69, 4.19]} & 76.9 {\scriptsize[73.3, 80.2]} & 43.42 {\scriptsize[43.10, 43.74]} & 7.04 {\scriptsize[6.72, 7.34]} \\
IDAttn$^\dagger$~\cite{breakingpoint} & 27.33 {\scriptsize[27.05, 27.63]} & 25.27 {\scriptsize[24.91, 25.63]} & 5.98 {\scriptsize[5.63, 6.33]} & 97.0 {\scriptsize[95.7, 98.2]} & 43.12 {\scriptsize[42.83, 43.42]} & 4.93 {\scriptsize[4.56, 5.29]} \\
LayerEdit~\cite{layeredit} & 24.52 {\scriptsize[24.18, 24.87]} & 24.02 {\scriptsize[23.65, 24.39]} & 6.12 {\scriptsize[5.69, 6.56]} & 95.2 {\scriptsize[93.9, 96.5]} & 40.83 {\scriptsize[40.38, 41.28]} & 3.28 {\scriptsize[3.00, 3.59]} \\
LoMOE~\cite{lomoe} & 25.22 {\scriptsize[24.87, 25.56]} & 24.93 {\scriptsize[24.56, 25.30]} & 6.11 {\scriptsize[5.60, 6.65]} & 94.7 {\scriptsize[93.3, 95.9]} & 42.07 {\scriptsize[41.72, 42.41]} & 4.62 {\scriptsize[4.31, 4.95]} \\
MIRAGE$^\dagger$~\cite{mirage} & 25.79 {\scriptsize[25.49, 26.08]} & 24.93 {\scriptsize[24.56, 25.31]} & 2.14 {\scriptsize[2.01, 2.27]} & 87.4 {\scriptsize[84.6, 90.0]} & 43.68 {\scriptsize[43.39, 43.98]} & 7.38 {\scriptsize[7.07, 7.68]} \\
MICE$^\dagger$~\cite{mice} & 26.66 {\scriptsize[26.40, 26.92]} & 25.10 {\scriptsize[24.73, 25.48]} & 8.13 {\scriptsize[7.49, 8.83]} & 96.3 {\scriptsize[95.3, 97.3]} & 43.03 {\scriptsize[42.70, 43.39]} & 5.82 {\scriptsize[5.47, 6.16]} \\
\textbf{Ours} & 27.51 {\scriptsize[27.24, 27.79]} & 25.30 {\scriptsize[24.91, 25.67]} & 3.63 {\scriptsize[3.41, 3.85]} & 98.3 {\scriptsize[97.2, 99.2]} & 43.45 {\scriptsize[43.13, 43.76]} & 6.79 {\scriptsize[6.47, 7.12]} \\
\midrule
\multicolumn{7}{@{}l}{\emph{LoMOE-Bench}} \\
End-to-end$^\dagger$ & 28.39 {\scriptsize[27.70, 29.09]} & 25.70 {\scriptsize[24.93, 26.47]} & 5.92 {\scriptsize[4.71, 7.38]} & 87.0 {\scriptsize[80.5, 92.4]} & 44.16 {\scriptsize[43.49, 44.84]} & 7.44 {\scriptsize[6.89, 7.95]} \\
Binding$^\dagger$ & 29.13 {\scriptsize[28.49, 29.75]} & 25.79 {\scriptsize[24.98, 26.63]} & 4.34 {\scriptsize[3.61, 5.20]} & 90.1 {\scriptsize[85.0, 94.4]} & 43.76 {\scriptsize[43.04, 44.48]} & 7.23 {\scriptsize[6.66, 7.80]} \\
IDAttn$^\dagger$~\cite{breakingpoint} & 30.05 {\scriptsize[29.42, 30.63]} & 26.14 {\scriptsize[25.31, 26.96]} & 5.65 {\scriptsize[4.81, 6.53]} & 97.9 {\scriptsize[94.6, 100.0]} & 43.37 {\scriptsize[42.64, 44.08]} & 6.50 {\scriptsize[5.83, 7.14]} \\
LayerEdit~\cite{layeredit} & 29.00 {\scriptsize[28.30, 29.69]} & 25.49 {\scriptsize[24.57, 26.41]} & 5.95 {\scriptsize[4.97, 7.02]} & 96.9 {\scriptsize[92.1, 100.0]} & 42.57 {\scriptsize[41.68, 43.44]} & 5.22 {\scriptsize[4.50, 5.92]} \\
LoMOE~\cite{lomoe} & 29.36 {\scriptsize[28.63, 30.08]} & 26.04 {\scriptsize[25.20, 26.87]} & 5.46 {\scriptsize[4.55, 6.43]} & 95.3 {\scriptsize[90.0, 99.0]} & 42.69 {\scriptsize[41.99, 43.38]} & 5.34 {\scriptsize[4.72, 5.98]} \\
MIRAGE$^\dagger$~\cite{mirage} & 29.40 {\scriptsize[28.71, 30.06]} & 26.25 {\scriptsize[25.42, 27.07]} & 2.07 {\scriptsize[1.78, 2.41]} & 94.8 {\scriptsize[90.2, 98.4]} & 44.07 {\scriptsize[43.30, 44.85]} & 7.72 {\scriptsize[7.23, 8.16]} \\
MICE$^\dagger$~\cite{mice} & 29.25 {\scriptsize[28.56, 29.91]} & 25.58 {\scriptsize[24.73, 26.43]} & 5.84 {\scriptsize[5.00, 6.78]} & 94.3 {\scriptsize[90.5, 97.5]} & 43.51 {\scriptsize[42.80, 44.23]} & 7.03 {\scriptsize[6.48, 7.59]} \\
\textbf{Ours} & 30.40 {\scriptsize[29.77, 31.02]} & 26.57 {\scriptsize[25.75, 27.38]} & 3.92 {\scriptsize[3.41, 4.49]} & 99.5 {\scriptsize[98.4, 100.0]} & 43.63 {\scriptsize[42.85, 44.42]} & 7.41 {\scriptsize[6.84, 7.91]} \\
\bottomrule

\end{tabular}}
\caption{\textbf{Means and 95\% confidence intervals} of the scores in \cref{tab:main}, each mean followed by its
interval (bootstrap over images, 5000 resamples). Columns and $^\dagger$ as in \cref{tab:main}. Each mean is over the images the method has for that score: 258 of MICE-Bench, all 64 of
LoMOE-Bench.}
\label{tab:supp_ci}
\end{table*}

\begin{figure*}[t]
  \centering
  \includegraphics[width=0.8\textwidth]{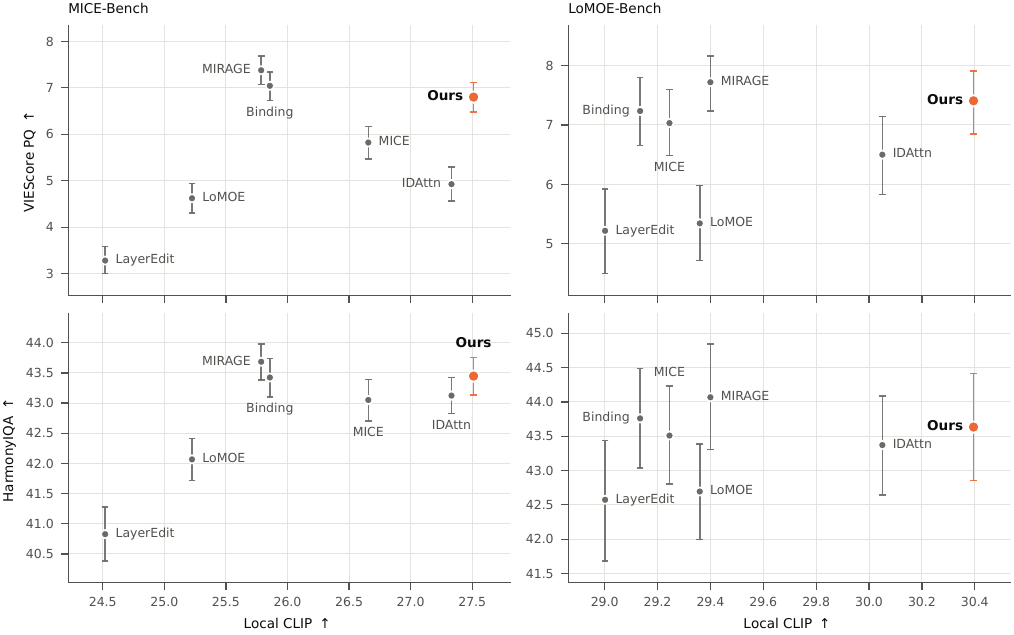}
  \caption{\textbf{Trade-off with 95\% confidence intervals}: VIEScore PQ (top) and HarmonyIQA (bottom) against
  Local CLIP, on MICE-Bench (left, 258 images) and LoMOE-Bench (right, 64). Bootstrap over images; only the
  interval of the quality score is drawn, the Local CLIP intervals are in \cref{tab:supp_ci}.}
  \label{fig:supp_tradeoff_ci}
\end{figure*}

\section{Confidence intervals}
\label{supp:ci}

\cref{tab:supp_ci} gives the 95\% confidence interval of every score in \cref{tab:main} that is averaged over
images. The intervals are bootstrapped over images (5000 resamples); for the attempt rate, an image is resampled
with all of its instances.

\paragraph{Perceptual quality.}
\cref{fig:supp_tradeoff_ci} repeats the trade-off of \cref{fig:tradeoff} against Local CLIP, with the interval of
each quality score drawn through every point. On MICE-Bench, the VIEScore PQ interval
of \ours{} ($[6.47, 7.12]$) lies above those of the two methods that edit every instance as reliably (MICE
$[5.47, 6.16]$, IDAttn $[4.56, 5.29]$) and overlaps those of Binding and MIRAGE, which edit fewer instances (AR
$76.9\%$ and $87.4\%$). The end-to-end run (\cref{tab:supp_ci}; not drawn, as in \cref{fig:tradeoff}), which also edits fewer
instances ($89.4\%$), lies above it. HarmonyIQA
separates the methods far less: apart from LayerEdit and LoMOE, every mean falls within $43.0$--$43.9$, and the interval of
\ours{} overlaps all of them. On LoMOE-Bench, with 64 images, all intervals are wide: the interval of \ours{} overlaps that of
every other method on HarmonyIQA, and of every method but LayerEdit and LoMOE on PQ.

\section{Evaluation metrics}
\label{supp:metrics}

\begin{figure*}[t]
  \centering
  \includegraphics[width=\textwidth]{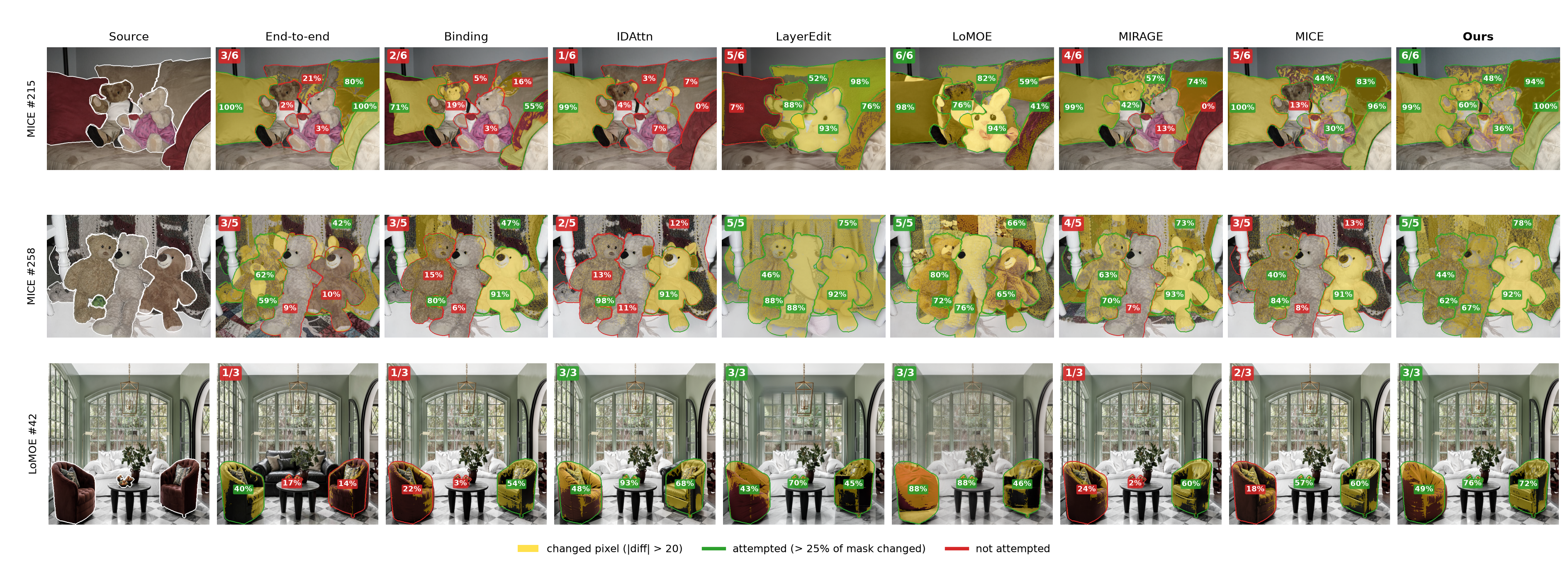}
  \caption{\textbf{Attempt rate (AR), as the metric sees it.} An instance counts as attempted (green) when more than 25\% of its mask changes (yellow), whether or not the change is the requested edit.}
  \label{fig:supp_attempt}
\end{figure*}

Attempt rate and instance count use heuristic rules to classify instances as attempted, retained, removed, or merged. Below, we describe the rules and show examples of their outputs and errors. We also provide the prompt used for VIEScore PQ.

\subsection{Attempt rate}
\label{supp:ar}
An instance counts as attempted if more than $25\%$ of its mask pixels change by more than $20$ (mean absolute
RGB difference, $0$--$255$). AR measures whether an instance changed, not whether the edit is correct (\cref{fig:supp_attempt}).

\subsection{Instance count}
\label{supp:objcons}
\begin{figure*}[t]
  \centering
  \includegraphics[width=\textwidth]{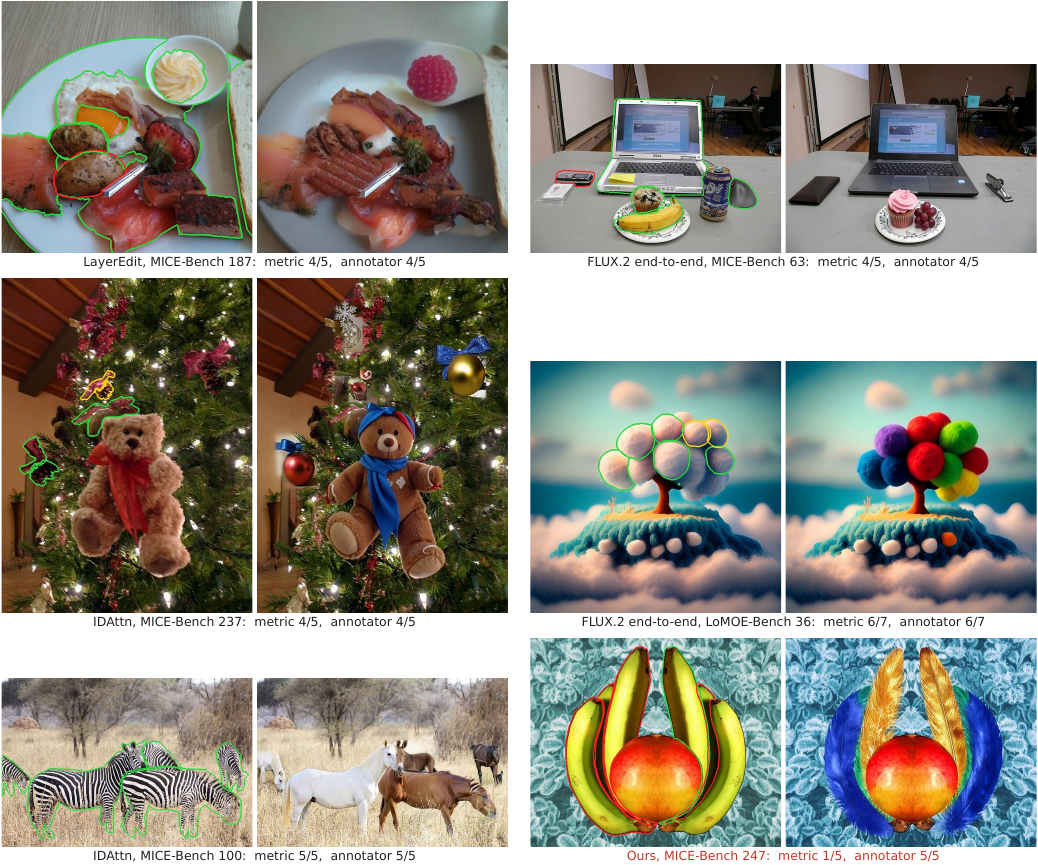}
  \caption{\textbf{Instance count, as the metric sees it.} Per example: the source with the target instances
  outlined as the metric classifies them in the edit (green: still there, red: gone, yellow: merged with another
  target), and the edit. Below: the metric's count and the annotator's. Top: an object removed, and objects that
  vanish into a uniform edit; middle: merged instances; bottom left: all kept; bottom right (red), a miss: the
  feathers replace the bananas in shape, and the annotator counts all five.}
  \label{fig:supp_objcount}
\end{figure*}

\begin{figure*}[t]
  \centering
  \includegraphics[width=\textwidth]{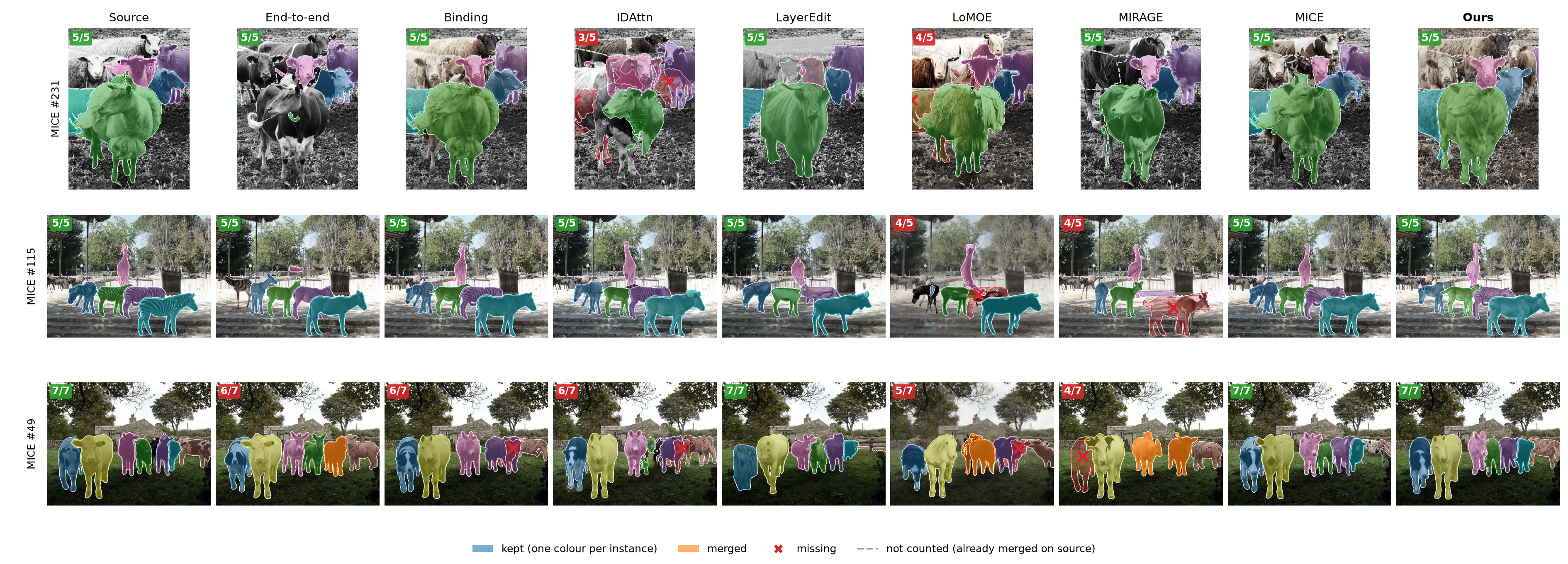}
  \caption{\textbf{Instance count comparison.} 3 cases of instance count evaluation across different baselines.}
  \label{fig:supp_objcount_cmp}
\end{figure*}

Each instance is segmented by SAM2~\cite{sam2} from one point inside its source mask. A mask is \emph{gone} if
less than $30\%$ of it lies inside the source mask, and masks with IoU $\geq 0.5$ are \emph{merged}; the count is
the masks left. Instances already gone or merged on the source are left out, so the source scores $100\%$.
\cref{fig:supp_objcount_cmp} compares the instance count of different baselines on three examples. An unedited instance is always kept, so read IC together with AR: Binding scores highest on it while editing the fewest instances (\cref{tab:main}). \cref{fig:supp_objcount} shows how the metric classifies instances, including a false loss where an edit reshapes an object and the point segments a different region (bottom right); its agreement with a human annotator is reported in Sec.~C.5.

\subsection{Attribute Leakage Margin}
\label{supp:alm}
We formulate another metric to measure the attribute leakage of edits, namely whether an edit target gets edited
into wrong instances. To test whether an attribute leaks, we evaluate whether an edited instance looks like the
target of another instance more than its own. For instance $i$, let $x_i$ and $\hat{x}_i$ be its masked crops in
the source and the edited image, $t_j$ the target prompt of instance $j$, and $s$ the CLIP similarity
($100\times$ cosine, ViT-B/16). Instances can resemble each other's targets before any edit (two glasses are both
close to ``a glass of coke''), so we measure the change $\Delta s_i(t)=s(\hat{x}_i,t)-s(x_i,t)$ instead, and
compare the gain towards the instance's own target with its largest gain towards another's:
\begin{equation}
  \mathrm{ALM}=\frac{1}{|\mathcal{I}|}\sum_{i\in\mathcal{I}}
  \Big[\Delta s_i(t_i)-\max_{j\in\mathcal{J}_i}\Delta s_i(t_j)\Big],
  \label{eq:alm}
\end{equation}
where $\mathcal{J}_i$ holds the other instances of the image, excluding those with the same target as $i$ or an
overlapping mask. A high ALM means each instance became its own target and not another's; ALM $<0$ means
instances moved further towards another target than their own, and an unedited instance scores $0$.

\begin{table}[h]
  \centering
  \footnotesize
  \begin{tabular}{@{}lcc@{}}
    \toprule
    Method & MICE-Bench & LoMOE-Bench \\
    \midrule
    End-to-end                    & $-0.50$ & $0.46$ \\
    Binding                       & $1.08$  & $3.14$ \\
    IDAttn~\cite{breakingpoint}   & $1.15$  & $3.19$ \\
    LayerEdit~\cite{layeredit}    & $-1.19$ & $2.45$ \\
    LoMOE~\cite{lomoe}            & $-0.78$ & $2.26$ \\
    MIRAGE~\cite{mirage}          & $-0.30$ & $2.44$ \\
    MICE~\cite{mice}              & $1.56$  & $3.03$ \\
    \textbf{Ours}                 & $\mathbf{1.88}$ & $\mathbf{3.63}$ \\
    \bottomrule
  \end{tabular}
  \caption{\textbf{Attribute Leakage Margin} (\cref{eq:alm}, $\uparrow$) on the images every method completed (254
  MICE-Bench, 64 LoMOE-Bench).}
  \label{tab:supp_alm}
\end{table}

\paragraph{Results.} \cref{tab:supp_alm} reports the ALM of every method. \ours{} has the highest margin on both
benchmarks, $1.88$ on MICE-Bench and $3.63$ on LoMOE-Bench. On MICE-Bench it is above MICE ($1.56$), IDAttn
($1.15$) and Binding ($1.08$) (paired Wilcoxon over images against \ours{}, $p<10^{-5}$ for every method), and
End-to-end, MIRAGE, LoMOE and LayerEdit have negative margins: their instances moved further towards another
instance's target than towards their own. On LoMOE-Bench, every margin is positive; the lead of
\ours{} over IDAttn ($3.19$) is not significant ($p=0.07$), and $p<0.003$ against every other method.

\subsection{VIEScore PQ}
\label{supp:vie}
Gemini 3.5 Flash-Lite judges each edited image alone (temperature $0$), without the source or the instruction,
using VIEScore's perceptual-quality prompt unchanged (\cref{fig:supp_vieprompt}). It returns a naturalness and an
artifact score on $0$--$10$, and we take the minimum of the two as PQ, as in VIEScore~\cite{viescore}.

\newsavebox{\vieprompt}
\begin{lrbox}{\vieprompt}
\begin{minipage}{0.92\textwidth}
\footnotesize
\begin{verbatim}
You are a professional digital artist. You will have to evaluate the
effectiveness of the AI-generated image(s) based on the given rules.

You will have to give your output in this way (Keep your reasoning concise
and short.):
{
  "score" : [...],
  "reasoning" : "..."
}

RULES:

The image is an AI-generated image. The objective is to evaluate how
successfully the image has been generated.

On a scale 0 to 10:
A score from 0 to 10 will be given based on image naturalness.
(
0 indicates that the scene in the image does not look natural at all or
gives an unnatural feeling such as a wrong sense of distance, wrong shadow,
or wrong lighting.
10 indicates that the image looks natural.
)
A second score from 0 to 10 will rate the image artifacts.
(
0 indicates that the image contains a large portion of distortion,
watermarks, scratches, blurred faces, unusual body parts, or subjects not
harmonized.
10 indicates the image has no artifacts.
)
Put the score in a list such that output score = [naturalness, artifacts]
\end{verbatim}
\end{minipage}
\end{lrbox}

\begin{figure*}[t]
  \centering
  \fbox{\usebox{\vieprompt}}
  \caption{\textbf{VIEScore PQ prompt}, sent with each edited image alone.}
  \label{fig:supp_vieprompt}
\end{figure*}

\subsection{User study}
\label{supp:userstudy}
\paragraph{Instance Count Metric.} To validate instance count, an annotator verified the metric's object count on 150 random edited images (100 MICE-Bench, 50 LoMOE-Bench), confirming it or giving the true count. On MICE-Bench, counts match on 80\% of images (ICC $=0.63$, 95\% CI $[0.36, 0.87]$) and method rankings agree (Kendall $\tau=0.71$); on LoMOE-Bench, all 50 match.

\paragraph{Pairwise Preference.} Twenty raters compared \ours{} with a baseline on 25 image pairs (13 MICE-Bench, 12 LoMOE-Bench; 2--6 edited instances), giving 1{,}000 answers. Each pair takes a random image and a random baseline (MICE, IDAttn, LayerEdit, MIRAGE or Binding), and the two edits are shown unlabelled in random order next to the source image, the instance masks and the list of edits. Raters answered two questions, which edit completes the requested replacements and which looks more natural, choosing A, B or tie. Of the answers that pick a side, raters preferred \ours{} in $80.1\%$ on edit completion and in $68.4\%$ on quality.

\paragraph{Perceptual Quality Metrics.} 
We assess how well HarmonyIQA and VIEScore PQ reflect human preferences for image naturalness using the 25 image pairs from our user study. Following~\cite{zhang2018unreasonableeffectivenessdeepfeatures}, we compute the 2AFC agreement as the fraction of human responses that favor the image ranked higher by each metric, assigning half credit to tied responses and averaging across image pairs. We additionally report agreement over non-tied responses (Decided). As shown in \cref{tab:supp_userstudy}, both metrics achieve agreement above chance, with VIEScore PQ achieving higher agreement than HarmonyIQA ($71.5\%$ vs.\ $63.3\%$). Notably, the agreement of VIEScore PQ is comparable to the inter-rater agreement ($69.4\%$), supporting its use in our accuracy--quality analysis.


\begin{table}[h]
  \centering
  \small
  \caption{\textbf{Agreement with human quality judgement} on the 25 user-study pairs (20 raters). 2AFC: mean fraction of raters who prefer the image the metric ranks higher~\cite{zhang2018unreasonableeffectivenessdeepfeatures}, with 95\% CI over pairs; Human: one rater against another. Decided: agreement on the answers that pick a side.}
  \label{tab:supp_userstudy}
  \begin{tabular}{lcc}
    \toprule
    & 2AFC (\%) $\uparrow$ & Decided (\%) $\uparrow$ \\
    \midrule
    Chance     & 50.0 & 50.0 \\
    Human      & 69.4 & -- \\
    \midrule
    HarmonyIQA & 63.3 {\scriptsize $\pm$11.3} & 65.8 \\
    VIEScore PQ & \textbf{71.5} {\scriptsize $\pm$9.0} & \textbf{74.9} \\
    \bottomrule
  \end{tabular}
\end{table}

\section{Qualitative results}
\label{supp:qualitative}

\begin{figure*}[t]
  \centering
  \includegraphics[width=\textwidth]{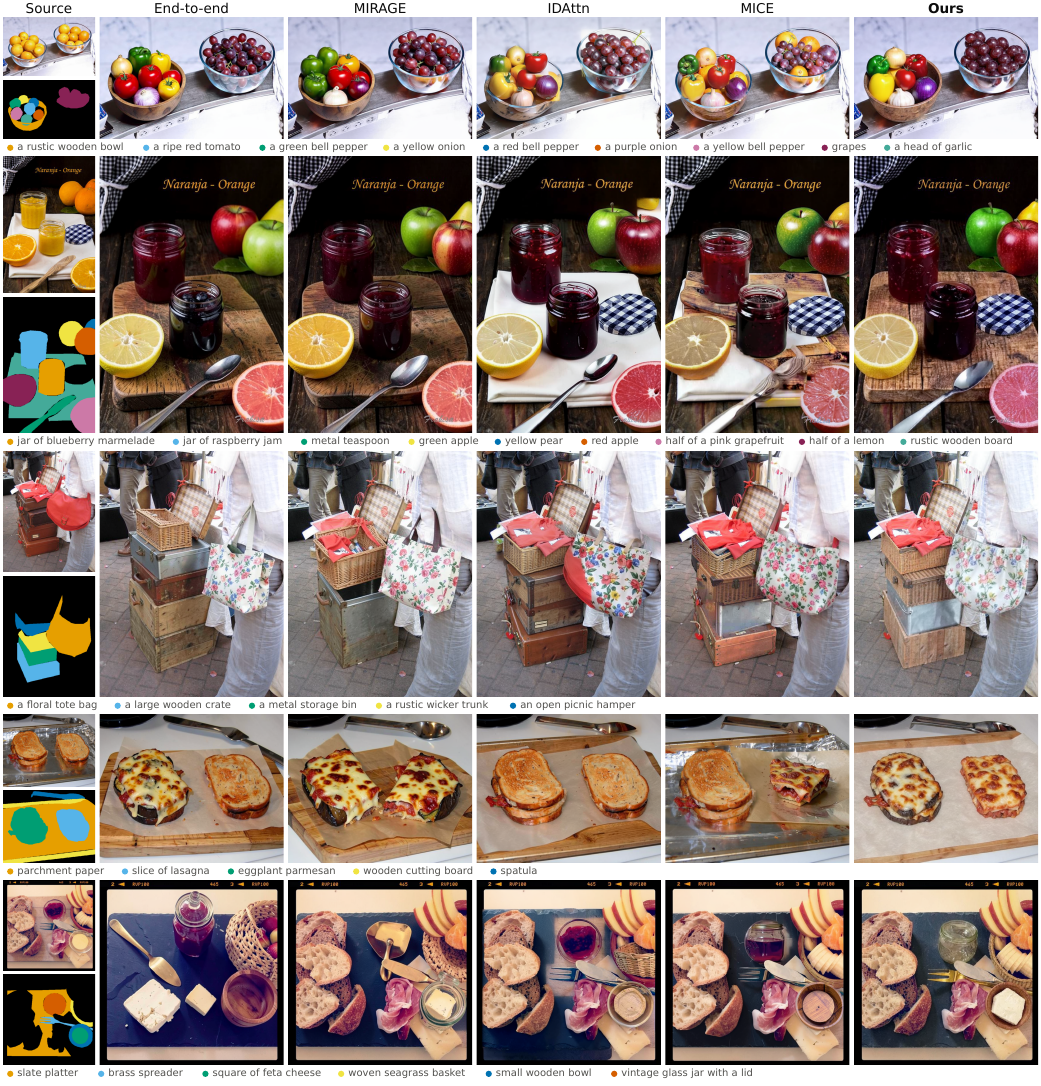}
  \caption{\textbf{More qualitative results} on MICE-Bench 08, 30, 90, 143 and 254. Per row: source, instance masks,
  the baselines and \ours{}; below, the target prompt of each instance next to a dot of its mask colour.}
  \label{fig:supp_qualitative}
\end{figure*}

\cref{fig:supp_qualitative} shows more MICE-Bench results in the layout of \cref{fig:qualitative}.

\subsection{Failure cases}
\label{supp:failure}

\begin{figure*}[t]
  \centering
  \includegraphics[width=\textwidth]{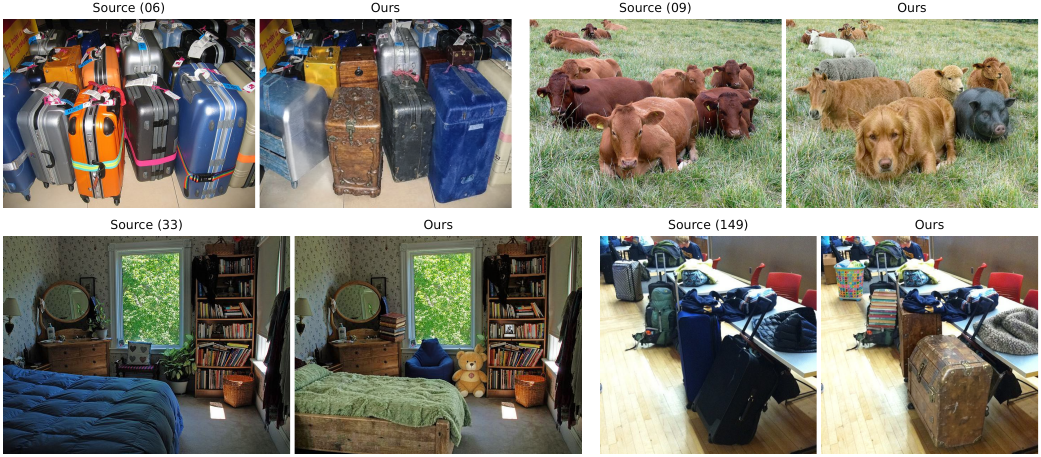}
  \caption{\textbf{Failure cases: hazy edits.} Source and \ours{} at the default strengths on MICE-Bench 06, 09, 33
  and 149. The edited instances come out less vivid than the unedited regions around them.}
  \label{fig:supp_failure}
\end{figure*}

The most common failure mode we observe is reduced color saturation and contrast in edited instances, resulting in a haze-like appearance relative to the unedited regions (\cref{fig:supp_failure}). This effect becomes more pronounced with stronger steering (\cref{supp:strength}), suggesting that excessive directional intervention may interfere with the model's natural rendering of local appearance, even when the magnitude of residual-update deviations is preserved. An interesting direction for future work is to adapt steering strengths to individual instances and their local visual characteristics, rather than using fixed strengths across all instances.

\section{Second backbone: LongCat-Image-Edit}
\label{supp:longcat}

We apply the same rotational steering to a second step-distilled MMDiT backbone,
LongCat-Image-Edit-Turbo\footnote{Meituan LongCat Team, LongCat-Image Technical Report, arXiv:2512.07584, 2025.
Model: \url{https://huggingface.co/meituan-longcat/LongCat-Image-Edit-Turbo}.}. Its 6.2B transformer has 10
double-stream and 20 single-stream blocks, and its text encoder, Qwen2.5-VL, encodes the instruction together with
the source image. It samples in 8 denoising steps without classifier-free guidance.

\subsection{Implementation details and differences}
\label{supp:longcat_impl}
Instead of applying the prompting and text binding of FLUX.2-klein unchanged, we report a different implementation
that we found more effective on this backbone.

\paragraph{Prompt format.} On FLUX.2-klein, each instance has its own prompt, ``Replace the \emph{[source]} with
\emph{[target]}'', after an empty global prompt. On LongCat-Image-Edit, we use the benchmark's single instruction for
the whole image, the same prompt as the end-to-end baseline (\cref{tab:supp_longcat_prompts}). The instruction anchor
$a^{\mathrm{t}}_k$ is read from instance $k$'s target phrase inside this instruction (matched without its article,
plural allowed). The phrase is found for 1741 of the 2018 instances ($86\%$); the others get no instruction term.

\begin{table}[t]
  \centering
  \footnotesize
  \begin{tabular}{@{}p{0.97\columnwidth}@{}}
    \toprule
    \textbf{FLUX.2-klein}: an empty global prompt and one prompt per instance, each bound to its mask \\
    \midrule
    $p_1$: Replace the wine glass with frosted mug of beer \\
    $p_2$: Replace the wine glass with tall glass of orange juice \\
    $p_3$: Replace the pizza with platter of artisanal cheeses and meats \\
    $p_4$: Replace the wine glass with glass of sparkling water with lemon \\
    $p_5$: Replace the wine glass with glass of cold iced tea \\
    \midrule
    \textbf{LongCat-Image-Edit}: one instruction, no binding \\
    \midrule
    Please replace the wine glass in the bottom left with a \emph{frosted mug of beer}, the wine glass in the back
    center with a \emph{glass of sparkling water with lemon}, the pizza in the center with a \emph{platter of artisanal
    cheeses and meats}, the wine glass in the back right with a \emph{glass of cold iced tea}, and the wine glass in
    the bottom right with a \emph{tall glass of orange juice}. \\
    \bottomrule
  \end{tabular}
  \caption{\textbf{Prompt formats} on MICE-Bench sample 02. Italic: the target phrases from which the instruction
  anchors $a^{\mathrm{t}}_k$ are read on LongCat-Image-Edit.}
  \label{tab:supp_longcat_prompts}
\end{table}

\paragraph{Steering and attention masking.} We keep the four terms, rotations and schedule
(\cref{tab:schedule}), applied after each of the 30 blocks, with the instance masks selecting the tokens each term
acts on. The instruction anchor is centred by the mean update over all instruction tokens. We remove the regional text binding: no attention mask is applied to the text prompt, so
the model's attention is left unchanged.

\subsection{Results}
\label{supp:longcat_results}
On the 258 MICE-Bench images of \cref{tab:main}, \ours{} improves over the end-to-end edit (\cref{tab:supp_longcat}):
Loc~C from $26.44$ to $26.88$, MAE$_B$ from $14.73$ to $12.60$, AR from $99.0\%$ to $99.7\%$ and IC
from $74.63\%$ to $83.12\%$, with Tgt~C on par ($25.95$ vs.\ $26.05$). PQ is lower ($6.45$ vs.\ $7.47$).
The same steering strategy thus transfers to a second MMDiT backbone with only small implementation changes
(prompt format, no regional text binding and a centred instruction anchor): it improves edit accuracy,
instance separation and background preservation over the backbone's own edit, at some cost in perceptual quality.

\begin{table}[t]
  \centering
  \footnotesize
  \setlength{\tabcolsep}{3pt}
  \begin{tabular}{@{}lcccccc@{}}
    \toprule
    Method & Loc C$\uparrow$ & Tgt C$\uparrow$ & MAE$_B\!\downarrow$ & AR$\uparrow$ & IC$\uparrow$ & PQ$\uparrow$ \\
    \midrule
    End-to-end & 26.44          & \textbf{26.05} & 14.73          & 99.0          & 74.63          & 7.47 \\
    \ours{}    & \textbf{26.88} & 25.95          & \textbf{12.60} & \textbf{99.7} & \textbf{83.12} & 6.45 \\
    \bottomrule
  \end{tabular}
  \caption{\textbf{LongCat-Image-Edit-Turbo} on the 258 MICE-Bench images of \cref{tab:main} (2018 instances).
  End-to-end: the model's own edit with the single instruction. Metrics as in \cref{tab:main}; bold marks the best
  value in the edit-accuracy columns (Loc~C to IC).}
  \label{tab:supp_longcat}
\end{table}

\section{Full edit-strength grid}
\label{supp:strength}

\begin{figure*}[p]
  \centering
  \includegraphics[width=\textwidth]{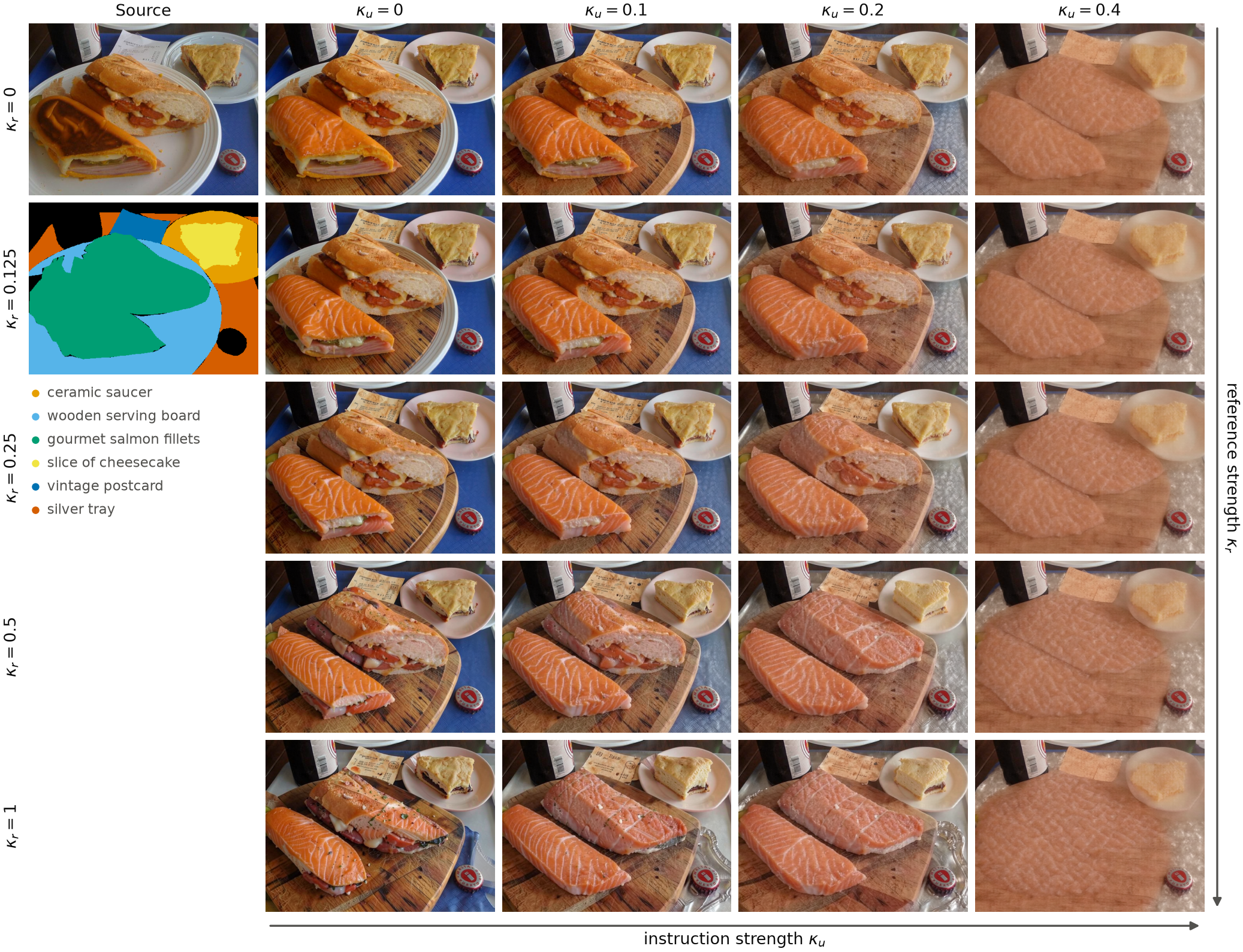}
  \caption{\textbf{Reference strength $\kappa_r$ $\times$ instruction strength $\kappa_u$}, MICE-Bench sample,
  every instance edited. First column: source, instance masks and target prompts. Separation and background terms
  at their defaults; \ours{} is $\kappa_r=0.25$, $\kappa_u=0.2$.}
  \label{fig:supp_grid}
\end{figure*}

\cref{fig:supp_grid} extends \cref{fig:scale} to the full grid of reference strength $\kappa_r$ (rows) and
instruction strength $\kappa_u$ (columns) on MICE-Bench sample 276, with every instance edited and the separation
and background terms at their defaults. \ours{} uses $\kappa_r=0.25$, $\kappa_u=0.2$ on every image.

\paragraph{Edit completion.} The two term do complementary work. Reference repulsion alone
(first column, $\kappa_u=0$) moves the result further from the source as $\kappa_r$ grows, but does not make the
edit: at $\kappa_r=1$ the back sandwich half is still a sandwich, and the tray turns white without a silver
texture. Instruction attraction alone (top row, $\kappa_r=0$) brings in the target: the front half
becomes a salmon fillet and the tray takes a silver texture at $\kappa_u=0.2$, but the back half stays bread until
$\kappa_u=0.4$, by which point the whole image has blurred. With both (middle columns, $\kappa_u=0.1$--$0.2$),
raising $\kappa_r$ completes the edits that neither anchor makes alone: both halves become salmon, the slice
becomes cheesecake and the tray turns silver, most clearly in the bottom row ($\kappa_r=1$).

\paragraph{Image quality.} In the last column ($\kappa_u=0.4$), too much instruction attraction blurs the image, and
steering away from the source degrades it further. At $\kappa_r=0$ the two fillets are blurred but remain separate
shapes; as $\kappa_r$ grows they lose their outlines and merge into one patch of salmon texture.

\section{Ablations}
\label{supp:ablation}

\cref{tab:supp_ablation} ablates three design choices on the 258 MICE-Bench images of \cref{tab:main}, with all
other terms and strengths unchanged.

\begin{table}[t]
  \centering
  \footnotesize
  \setlength{\tabcolsep}{2pt}
  \begin{tabular}{@{}lcccccc@{}}
    \toprule
    Variant & Loc C$\uparrow$ & Tgt C$\uparrow$ & MAE$_B\!\downarrow$ & AR$\uparrow$ & IC$\uparrow$ & PQ$\uparrow$ \\
    \midrule
    \ours{}             & 27.51 & 25.30 &  3.63 & 98.3 & 97.54 & 6.79 \\
    \midrule
    Whole update        & 27.30 & 25.00 & 10.41 & 99.7 & 95.91 & 4.47 \\
    Anchor $-$ own      & 27.47 & 25.25 &  3.66 & 98.1 & 97.90 & 6.54 \\
    Anchor $-$ all      & 27.56 & 25.26 &  3.62 & 98.4 & 97.90 & 6.36 \\
    $\kappa_g=0$        & 27.52 & 25.30 &  3.68 & 98.5 & 95.07 & 6.91 \\
    \bottomrule
  \end{tabular}
  \caption{\textbf{Ablations} on the 258 MICE-Bench images of \cref{tab:main} (2018 instances), all other terms and
  strengths unchanged. Whole update: the rotation turns $\Delta^{x}_i$ instead of $\boldsymbol{\delta}^{x}_i$
  (\cref{supp:whole}). Anchor $-$ own / all: the instruction anchor minus the mean update over the instance's own
  prompt / over all prompts (\cref{supp:centring}). $\kappa_g=0$: no separation term (\cref{supp:separation}).
  Metrics as in \cref{tab:main}.}
  \label{tab:supp_ablation}
\end{table}

\subsection{Effect of Residual Centering}
\label{supp:whole}

In \cref{eq:centre}, we steer only the token-specific deviation $\boldsymbol{\delta}^{x}_i$ while leaving the shared mean component $\bar{\Delta}^{x}$ untouched. To examine the importance of this decomposition, we instead apply rotation directly to the entire residual update $\Delta^{x}_i$, keeping all steering strengths unchanged.

\begin{figure*}[t]
  \centering
  \includegraphics[width=\textwidth]{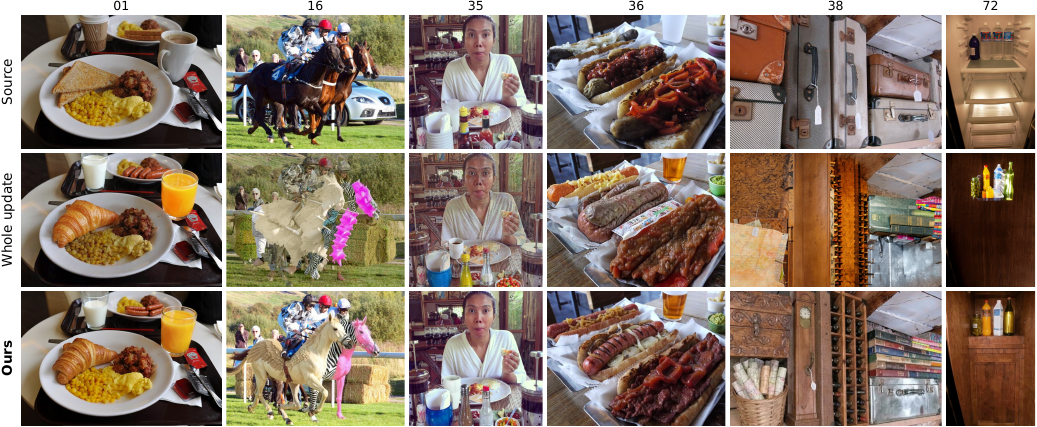}
  \caption{\textbf{Turning the whole residual update} instead of its token-specific part (\cref{eq:centre}), same
  strengths, MICE-Bench. Top: source; middle: whole update turned; bottom: \ours{}.}
  \label{fig:supp_whole}
\end{figure*}

As shown in \cref{tab:supp_ablation}, steering the entire update yields comparable CLIP scores but substantially degrades background preservation and perceptual quality. Specifically, background MAE increases from $3.63$ to $10.41$, IC drops from $97.54\%$ to $95.91\%$, and VIEScore PQ decreases from $6.79\pm0.32$ to $4.47\pm0.34$ (95\% CI; $p<10^{-24}$, paired Wilcoxon test). The qualitative results in \cref{fig:supp_whole} further illustrate such degradation. These findings suggest that modifying the shared component of residual updates can disrupt visual generation without providing additional editing benefits, highlighting the importance of confining steering to token-specific deviations.



\subsection{Effect of Instruction Anchor Centering}
\label{supp:centring}

While we center latent and reference-image residual updates, we construct the instruction anchor $a^{\mathrm{t}}_k$ directly from the raw residual updates of the target words. To examine this design choice, we compare the raw anchor with two centered variants, obtained by subtracting the mean residual update over either the corresponding instance prompt or all instance prompts.
As shown in \cref{tab:supp_ablation}, centering the instruction anchor has little effect on editing accuracy but reduces perceptual quality. VIEScore PQ decreases from $6.79$ to $6.54$ with instance-level centering ($p=0.02$) and to $6.36$ with global centering ($p<0.001$). These results suggest that the information removed by instruction centering may contribute to perceptual quality, motivating our use of raw target-word residual updates as instruction anchors.


\subsection{Boundary-aware separation strength}
\label{supp:separation}

\begin{figure*}[p]
  \centering
  \includegraphics[width=\textwidth]{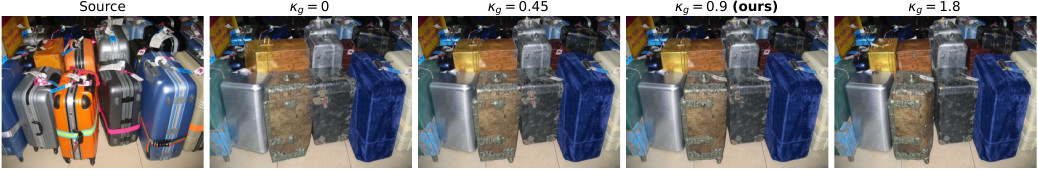}
  \caption{\textbf{Boundary-aware separation strength} $\kappa_g$ on MICE-Bench sample 06, every instance edited,
  other terms at their defaults. At $\kappa_g=0$ the two middle trunks merge into one chest; the default
  $\kappa_g=0.9$ keeps them apart.}
  \label{fig:supp_separation}
\end{figure*}

\cref{fig:supp_separation} steps the separation strength $\kappa_g$ (\cref{eq:separation}) from $0$ to twice its
default on MICE-Bench sample 06, a row of touching suitcases; reference repulsion, instruction attraction, and background preservation are
at their defaults. Without separation ($\kappa_g=0$), neighbouring instances that are edited toward similar
targets merge: the brown and the black trunk in the middle become one wide chest under a single metal band. As $\kappa_g$ grows, the boundary between
them reappears, while the edits themselves stay the same, because the term only turns the tokens near a
neighbour. The mean turn of the instance tokens and the size of the edit hardly change across the row, so the separation term changes where objects part, not how strongly they are edited.

On the 258 images of \cref{tab:supp_ablation}, removing the term doubles the number of objects lost, from 47 to
94 of 1908 (Instance Count $97.54\%$ vs.\ $95.07\%$), at unchanged quality (PQ $6.79$ vs.\ $6.91$, $p=0.25$).

\end{document}